\RequirePackage[T1]{fontenc}
\documentclass[letterpaper,10pt,journal,twoside]{IEEEtran}
\usepackage{cite}
\usepackage{mathtools,amssymb}
\usepackage{siunitx}
\usepackage{booktabs}
\usepackage{graphicx}
\usepackage{xcolor}
\usepackage{subcaption}
\usepackage[linesnumbered,ruled,vlined]{algorithm2e}
\usepackage[hidelinks,hypertexnames=false]{hyperref}

\definecolor{signalcolor}{HTML}{57068C}
\definecolor{mppicolor}{HTML}{B3A369}
\definecolor{dialcolor}{HTML}{C41230}
\definecolor{cemcolor}{HTML}{1F77B4}
\definecolor{ppocolor}{HTML}{FF7F0E}
\SetCommentSty{textit}
\newcommand{\resulttablefont}{\small}
\newcommand{\paperTitle}{Signal-MPC: Entropy-Constrained Sampling MPC via Natural Gradients}
\newcommand{\paperKeywords}{Optimization and Optimal Control, Multi-Contact Whole-Body Motion Planning and Control, Legged Robots}
\newcommand{\introOpening}{\IEEEPARstart{S}{ampling}-based}
\hypersetup{
  pdftitle={\paperTitle},
  pdfauthor={Jianghan Zhang, Irving Fang, Amey Joshi, Armand Jordana, Brian Plancher, Ludovic Righetti, Chen Feng},
  pdfkeywords={\paperKeywords}
}

\begin{document}
\ifdefined\XeTeXversion
\fi
\title{\paperTitle}
\markboth{IEEE Robotics and Automation Letters. Preprint Version. Accepted December, 2026}
{Zhang \MakeLowercase{\textit{et al.}}: Signal-MPC: Entropy-Constrained Sampling MPC}
\author{Jianghan~Zhang$^{1,2,*}$, Irving~Fang$^{1,*}$, Amey~Joshi$^{1,*}$, Armand~Jordana$^{1,3}$,\\
Brian~Plancher$^{2}$, Ludovic~Righetti$^{1}$, and Chen~Feng$^{1}$%
\thanks{Manuscript received: August 24, 2026; Revised: November 27, 2026; Accepted: December 23, 2026.}%
\thanks{This paper was recommended for publication by Editor Lucia Pallottino upon evaluation of the Associate Editor and Reviewers' comments. This work was supported by the National Science Foundation (NSF) under Award No.~2238968 and No.~2411369. \textit{(Corresponding author: Chen Feng, \texttt{cfeng@nyu.edu}.)}}%
\thanks{$^{*}$Jianghan Zhang, Irving Fang, and Amey Joshi contributed equally and share first authorship.}%
\thanks{$^{1}$Irving Fang, Ludovic Righetti, and Chen Feng are with New York University, Brooklyn, NY, USA. Jianghan Zhang, Amey Joshi, and Armand Jordana were with NYU when this work was performed.}%
\thanks{$^{2}$Jianghan Zhang and Brian Plancher are with Dartmouth College, Hanover, NH, USA.}%
\thanks{$^{3}$Armand Jordana is now with Technische Universit\"at Berlin and Fraunhofer HHI, Berlin, Germany.}%
\thanks{Digital Object Identifier (DOI): \href{https://doi.org/10.1109/LRA.2026.3770117}{10.1109/LRA.2026.3770117}.}}

\IEEEspecialpapernotice{\normalfont\normalsize Project page: \url{https://ai4ce.github.io/signal_mpc/}}
\AddToHookNext{shipout/foreground}{%
  \put(48bp,-759bp){\parbox[t]{516bp}{\centering\normalfont\fontsize{7}{8}\selectfont
    \textcopyright~2026 IEEE. Personal use of this material is permitted.
    Permission from IEEE must be obtained for all other uses, in any current or future media, including
    reprinting/republishing this material for advertising or promotional purposes, creating new collective works,
    for resale or redistribution to servers or lists, or reuse of any copyrighted component of this work in other works.\par}}%
}
\maketitle

\begin{abstract}
Standard model predictive path integral control (MPPI) updates only the mean of its Gaussian proposal, fixing its exploration scale, while unconstrained covariance adaptation can collapse the search distribution. Signal-MPC addresses both by updating the mean and covariance from MPPI's own rollouts through natural-gradient steps, and tracking an entropy target across planning cycles to sustain exploration. In simulation on the 19-DoF H1 humanoid, its full-matrix update has the highest walking success at each of five rollout budgets, averaging 78\% versus 54\% for MPPI, and the lowest mean box-pushing cost among the sampling methods tested. On H1 walking at 256 rollouts, it adds only 2.9\,ms of median planner latency over MPPI and meets a 20\,ms deadline. In ablations at 64 rollouts, removing the entropy term cuts H1 walking success from 23/30 to 1/30 with all else fixed. Finally, we demonstrate real-world deployment on a Unitree Go2 using onboard state estimation.
\end{abstract}


\section{Introduction} \label{sec:intro}
\providecommand{\introOpening}{Sampling-based}%
\introOpening{} model predictive control (MPC) has produced state-of-the-art results on contact-rich robotic tasks where costs are nonsmooth and derivatives are unreliable or unavailable. Enabled by GPU-parallel rollout evaluation, recent systems demonstrate real-time whole-body locomotion on legged robots~\cite{alvarez2025real,dial-mpc,schramm2026reference}, contact-rich manipulation~\cite{raicevic2026object}, and planning through learned world models~\cite{hansen2024td,wang2026westworld}. The Model Predictive Path Integral (MPPI) control algorithm underlies many of these results~\cite{2016WilliamsMPPI,williams2017model,williams2017informationtheoreticmodelpredictive}.

\begin{figure}[!t]
\centering
\includegraphics[width=0.9\columnwidth]{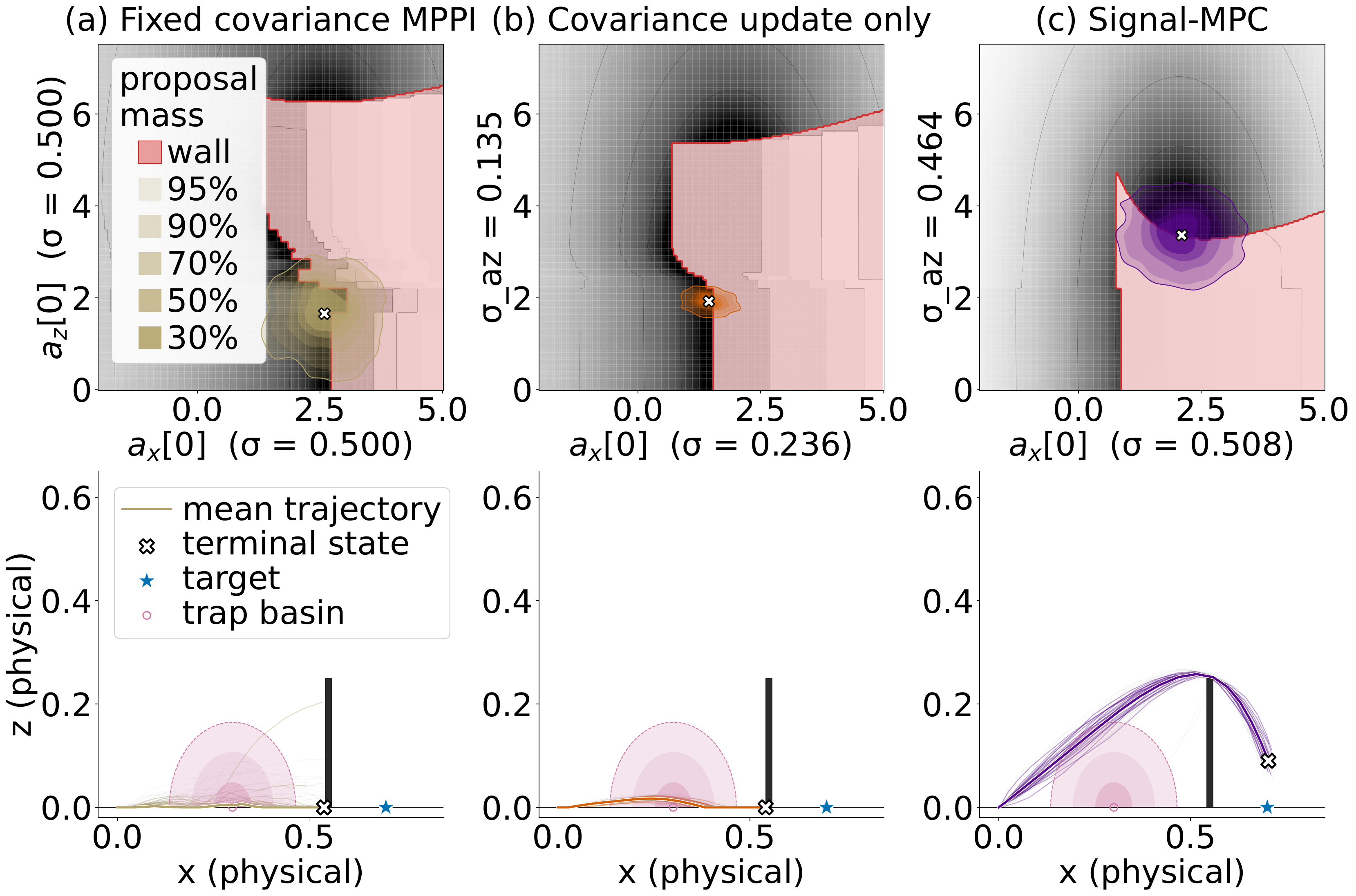}
\caption{\textbf{Wall-trap task.}
A point mass must reach a target ($\star$) beyond an infeasible wall in 300 iterations, while a shallow pre-wall trap creates a suboptimal local minimum. 
Top: cost landscape over the first control input ($a_x[0], a_z[0]$), with the remaining controls fixed to the current mean (dark is low cost), overlaid with proposal contours and mean ($\times$).
Bottom: sampled rollouts and mean trajectory. 
Signal-MPC continues to sample trajectories that clear the wall as its proposal moves away from the trap.}
\label{fig:wall_trap}
\vspace{-10pt}
\end{figure}

Standard MPPI uses cost-weighted samples to optimize the mean of its Gaussian proposal while keeping the covariance, and thus its exploration scale, fixed. Signal-MPC uses the same samples to optimize both the mean and the covariance.
Adapting the covariance online could improve the search, but doing so inside receding-horizon MPC raises three challenges as the update must: 
1) keep the covariance positive definite under noisy finite-sample estimates; 
2) avoid collapsing the proposal around an early suboptimal region; and 
3) remain cheap enough for high-dimensional control sequences at real-time rates.
Figure~\ref{fig:wall_trap} illustrates this trade-off as a fixed covariance misses the narrow feasible mode, and unconstrained adaptation collapses into the trap.

We derive Signal-MPC's natural-gradient updates from the MPPI soft-min objective with a minimum-entropy constraint on the Gaussian proposal. After each solve, we update the entropy multiplier by dual ascent. 
Our contributions are:
\begin{itemize}
    \item \textbf{Entropy regulation across MPC solves.} We formulate a minimum-entropy constraint on the Gaussian proposal and carry its multiplier from one solve to the next.

    \item \textbf{Positive-definite covariance updates.} We instantiate full, block-diagonal, and diagonal covariance updates for MPC using the positive-definite retraction of Lin et al.~\cite{lin2020handlingpositivedefiniteconstraintbayesian,lin2022tractablestructurednaturalgradient}. Block-diagonal updates retain correlations within each knot. Diagonal updates require only elementwise operations.

    \item \textbf{Robot performance and entropy ablations.} In simulation, the full-matrix update has the highest H1 walking success rate at each of five tested rollout budgets. Signal-MPC has the lowest mean box-pushing cost among the sampling methods tested. With the same covariance update and terminal reset, removing the entropy term reduces walking success on both robots. We also demonstrate real-world deployment on a Unitree Go2 using onboard state estimation.
\end{itemize}

\section{Related Work} \label{sec:related}

Model predictive control (MPC) is widely used in robotics~\cite{kuindersma2016optimization,DiCarlo2018,Meduri2023,Jordana2025,nguyen2024tinympc}, but contact introduces mode switches and nonsmooth costs that can make analytic derivatives unreliable or expensive~\cite{posa2014,Horak2019,lidec2024}.
Sampling-based MPC methods avoid the need for derivatives by using batches of forward rollouts rather than local linearizations, often treating the dynamics and cost as black-box functions~\cite{jordana2025introductionzeroorderoptimizationtechniques}.
Representative approaches include random shooting~\cite{howell2022predictive}, the Cross-Entropy Method (CEM)
~\cite{Chua2018,hafner2019learning,cem}, and Model Predictive Path Integral (MPPI) control~\cite{2016WilliamsMPPI,williams2017model,williams2017informationtheoreticmodelpredictive}.
Of these, MPPI has been applied to contact-rich robotics~\cite{alvarez2025real,dial-mpc}. Zeroth-order optimization work further interprets MPPI as optimizing a log-sum-exp soft-min surrogate, with the standard fixed-covariance mean update as a natural-gradient step~\cite{jordana2025introductionzeroorderoptimizationtechniques}.

Covariance adaptation in sampling MPC spans analytic, steering-based, and evolutionary approaches. CoVO-MPC designs the sampling covariance using cost-Hessian information~\cite{covompc}, while CC-MPPI and CCS-MPPI use covariance steering for constraints and disturbances~\cite{CC-MPPI,CCS-MPPI}. Variance-reduced MPPI absorbs a quadratic cost model into the Gaussian proposal and reweights samples by the model residual~\cite{schramm2026variance}. CMA-ES and natural evolution adapt search distributions across generations~\cite{akimoto2010bidirectional,wierstra2014natural,hansen2016cma}. PI$^2$-CMA updates the mean and covariance from exponentially weighted rollouts and adds base exploration noise to avoid premature convergence~\cite{stulp2012pi2cma}. For legged locomotion, DIAL-MPC~\cite{dial-mpc} uses a prescribed diffusion-style annealing schedule~\cite{ho2020denoising}. 

Entropy regularization is widely used to sustain exploration in control and reinforcement learning~\cite{Ziebart2010ModelingPA,rawlik2012stochastic,Kaito2023,
schulman2017equivalence,Haarnoja2017energy,sac}.
SAC tunes its temperature by a dual update to track a target entropy~\cite{sac}. MORE updates its search distribution from a fitted quadratic surrogate under KL and entropy constraints. In its experiments, MORE limits each entropy decrease to 1\% of the gap to a fixed minimum~\cite{abdolmaleki2015more}. CAS-MORE adapts the covariance scale from the evolution path of its mean updates~\cite{huttenrauch2024casmore}.

Signal-MPC instead combines covariance adaptation from MPPI's own cost-weighted rollouts with entropy feedback in a one- or few-update control cycle. It requires neither a quadratic surrogate nor a prescribed schedule, and carries its multiplier across solves to track a fixed entropy target.

\section{Background} \label{sec:background}
\label{sec:bg_gaussian}
At each control step, a finite-horizon control sequence from the current state \(x_0\in\mathbb R^{N_x}\) is optimized. Given controls \(u_{0:H-1}\), the state trajectory is generated by forward rollout, \(x_{t+1}=f_{\mathrm{dyn}}(x_t,u_t)\), \(t=0,\ldots,H-1\), implicitly satisfying the dynamics constraints through the simulation. The
trajectory is assigned the single-shooting cost, 
\begin{equation}
f_{x_0}(u_{0:H-1}):=\sum_{t=0}^{H-1}C_t(x_t,u_t)+C_H(x_H).
\label{eq:single_shooting}
\end{equation}
Rather than optimizing a single sequence, sampling-based MPC maintains a search distribution over a control parameter vector \(\mathbf U\in\mathbb R^{d}\) mapped to controls before rollout (here $d=N_kN_u$ spline-knot parameters, Sec.~\ref{sec:impl}).
Suppressing \(x_0\) and this mapping, we write \(f(\mathbf U)\) for the rollout cost and take the search distribution Gaussian, \(q_\theta(\mathbf U)=\mathcal N(\mathbf U\mid\mu,\Sigma)\), \(\theta=(\mu,\Sigma)\), with mean \(\mu\in\mathbb R^{d}\) and covariance \(\Sigma\in\mathbb S^{d}_{++}\).
Since \(f\) is available only through black-box rollouts, gradients of distributional objectives are estimated zeroth-order via Stein's identity, which moves derivatives onto the Gaussian score terms~\cite{stein2004use,nesterov2017random,zhu2022hessian}.

\label{sec:bg_ngd}
MPPI's exponential reweighting can be viewed as optimizing \(q_\theta\) under the soft-min objective~\cite{jordana2025introductionzeroorderoptimizationtechniques},
\begin{equation}
\label{eq:lse_utility}
J_\lambda(\theta):=-\lambda\log
\mathbb E_{\mathbf U\sim q_\theta}\!\left[\exp\!\left(-\tfrac1\lambda f(\mathbf U)\right)\right],
\end{equation}
with temperature \(\lambda>0\).
For samples \(\mathbf U^k\sim\mathcal N(\mu,\Sigma)\), define
\begin{equation}
w^k:=\frac{\exp(-f(\mathbf U^k)/\lambda)}{\sum_j\exp(-f(\mathbf U^j)/\lambda)}.
\label{eq:mppi_weights}
\end{equation}
Stein's identity gives the finite-sample gradient estimates
\begin{subequations}
\label{eq:utility_grads}
\begin{align}
\bar\nabla_\mu J_\lambda(\theta)&:=-\lambda\textstyle\sum_{k}w^k\Sigma^{-1}(\mathbf U^k-\mu),
\label{eq:utility_grad_x}\\
\bar\nabla_\Sigma J_\lambda(\theta)&:=\resizebox{0.60\linewidth}{!}{$
-\dfrac\lambda2\textstyle\sum_{k}w^k\bigl(\Sigma^{-1}(\mathbf U^k-\mu)(\mathbf U^k-\mu)^{\!\top}\Sigma^{-1}-\Sigma^{-1}\bigr).$}
\label{eq:utility_grad_S}
\end{align}
\end{subequations}
Natural gradient descent preconditions these estimates by the inverse Fisher information. For a Gaussian, its mean block is \(\Sigma\)~\cite{akimoto2010bidirectional}, giving
\(\mu\leftarrow\mu+\alpha\lambda\sum_k w^k(\mathbf U^k-\mu).\)
With \(\alpha=1/\lambda\), this recovers the MPPI update
\begin{equation}
\label{eq:mppi_mean_recovery}
\mu\leftarrow\textstyle\sum_k w^k\mathbf U^k.
\end{equation}

\label{sec:bg_covariance_retraction}

A joint update of the Gaussian search distribution must additionally
update \(\Sigma\). A direct additive step based on
\eqref{eq:utility_grad_S} need not preserve
\(\Sigma\succ0\) under finite step sizes. Lin et
al.~\cite{lin2020handlingpositivedefiniteconstraintbayesian,
lin2022tractablestructurednaturalgradient} propose the structured
natural-gradient retraction
\begin{equation}
\label{eq:structured_ngd_update}
\begin{split}
\mu&\leftarrow
\mu-\eta_\mu\,\Sigma\,\bar\nabla_\mu J_\lambda(\theta),\\
\Sigma^{-1}&\leftarrow
\Sigma^{-1}
+2\left(\eta_\Sigma G+\eta_\Sigma^2G\Sigma G\right),
\end{split}
\end{equation}
where \(G\in\mathbb S^{d}\) is a symmetric covariance direction.
The update agrees with the corresponding natural-gradient direction
to first order, while its quadratic term preserves positive
definiteness for finite step sizes.
The retraction can also be applied under a prescribed covariance
structure by restricting \(\Sigma\) and the symmetric direction \(G\)
accordingly. 

\section{Signal-MPC} \label{sec:method}
\label{sec:impl}
Signal-MPC instantiates \eqref{eq:structured_ngd_update} with an entropy-regulated covariance direction for full, block-diagonal, and diagonal covariance structures. Algorithms~\ref{alg:signal-MPC} and~\ref{alg:ngd} give the receding-horizon control loop and one NGD iteration, and Secs.~\ref{sec:method_entropy} and~\ref{sec:method_cov} detail its entropy constraint and covariance update.

Placing the search distribution over a dense control sequence requires sampling and updating \(HN_u\) variables. To reduce this dimension while keeping sampled trajectories smooth, as in prior work~\cite{alvarez2025real}, we instead place the Gaussian over \(N_k\) cubic-spline knots, \(\mathbf U\in\mathbb R^{N_kN_u}\), and obtain the dense \(HN_u\)-dimensional control sequence by cubic interpolation, \(u_{0:H-1}=\Pi_{\mathrm{spline}}(\mathbf U)\). This lowers the per-iteration cost and also suppresses high-frequency sampling noise.

To warm-start the next solve, we evaluate the spline at the control time steps, shift the resulting control sequence by one step, and evaluate the shifted sequence's cubic interpolant at the knot times. Let $A$ denote this linear knot-to-knot map. The mean shifts as $\mu'=A\mu$. Full transport sets $\Sigma'=A\Sigma A^\top$, carrying cross-knot terms, while marginal interpolation shifts each knot's variances separately. By default, both reset the terminal knot's covariance to its initial value. We denote either operation by \(\Sigma'\leftarrow\textit{Shift}(\Sigma)\).

\subsection{Minimum-Entropy Constraint}
\label{sec:method_entropy}
The update in Sec.~\ref{sec:bg_covariance_retraction} keeps \(\Sigma\) positive definite, but its determinant can still become arbitrarily small. The Gaussian proposal can therefore concentrate most of its probability mass in a small volume of knot space. We impose a minimum-entropy constraint on \(q_\theta\) to bound this volume from below. For a Gaussian proposal with \(d=N_kN_u\),
\begin{equation}
\mathcal H(\theta)=\tfrac12\log\!\big((2\pi e)^{d}\,|\Sigma|\big).
\label{eq:gaussian_entropy}
\end{equation}
The constrained problem is then
\begin{equation}
\min_{\theta}\; J_\lambda(\theta)
\quad\text{s.t.}\quad \mathcal H(\theta)\ge\bar{\mathcal H}.
\label{prob:entropy_constrained_TO}
\end{equation}
The implementation applies \eqref{eq:structured_ngd_update} to \(\widetilde J_\lambda=J_\lambda/\lambda\), with temperature fixed within each update, giving the Lagrangian
\begin{equation}
\mathcal L(\theta;\gamma)=\widetilde J_\lambda(\theta)
+\gamma\big(\bar{\mathcal H}-\mathcal H(\theta)\big),
\qquad\gamma\ge0.
\label{eq:entropy_lagrangian}
\end{equation}
Each solve takes \(K\) NGD steps with \(\gamma_t\) fixed (Sec.~\ref{sec:method_cov}), followed by one dual ascent step using the resulting proposal entropy:
\begin{equation}
\gamma_{t+1}\leftarrow
\operatorname{clip}_{[0,\gamma_{\max}]}\!\big[\gamma_t+\eta_\gamma\big(\bar{\mathcal H}-\mathcal H(\theta_{t+1})\big)\big].
\label{eq:dual}
\end{equation}
Problem~\eqref{prob:entropy_constrained_TO} sets a lower bound on proposal entropy. With a finite number of updates before each horizon shift, Signal-MPC tracks this target and individual proposals can fall below it (Fig.~\ref{fig:mechanism_diagnostics}).

\begin{algorithm}[t]
\DontPrintSemicolon
\caption{Signal-MPC \\ (NGD + dual ascent + receding horizon)}
\label{alg:signal-MPC}
\KwIn{$\mu_0, \Sigma_0,\gamma_0,\gamma_{\max},\bar{\mathcal H},\lambda,\eta_\mu,\eta_\Sigma,\eta_\gamma$; $N,N_k,N_u,K$;
$\textsf{structure}\in\{\textsf{full},\textsf{blkdiag},\textsf{diag}\}$}
\KwOut{controls over time}
\BlankLine

$\mu \gets \mu_0$;\ $\Sigma \gets \Sigma_0$;\ $\gamma \gets \gamma_0$\;

\While{\textit{task not complete}}{

$x_{\mathrm{cur}} \gets \textsc{ObserveState}()$

\tcp{Update the proposal using the same $\gamma$ (Alg.~\ref{alg:ngd})}
\For{$j=1$ \KwTo $K$}{
$(\mu,\Sigma) \gets \texttt{NGD}(x_{\mathrm{cur}}, \mu,\Sigma, \gamma,\lambda,\eta_\mu,\eta_\Sigma,N;\textsf{structure})$\;
}

\tcp{Update the multiplier once from the final proposal}
$\mathcal H \gets \tfrac12\log\!\big((2\pi e)^{N_kN_u}|\Sigma|\big)$\;
$\gamma \gets \operatorname{clip}_{[0,\gamma_{\max}]}\!\big[\gamma+\eta_\gamma(\bar{\mathcal H}-\mathcal H)\big]$
\tcp*[r]{Eq.~\eqref{eq:dual}}

$u_{0:H-1}\gets \Pi_{\mathrm{spline}}(\mu)$;
\textit{SendCommand}$(u_0)$;

$(\mu,\Sigma)\gets \textit{Shift}(\mu,\Sigma)$\;
}
\end{algorithm}
\begin{algorithm}[t]
\caption{\texttt{NGD} (one iteration)} %
\label{alg:ngd}
\DontPrintSemicolon
\KwIn{$x_0 \in \mathbb R^{N_x}$; $\mu\in\mathbb R^{N_kN_u}$, $\Sigma\in\mathbb S^{N_kN_u\times N_kN_u}_{++}$;  $\gamma\ge0$; $\lambda>0$; $\eta_\mu,\eta_\Sigma$; $N$; \textsf{structure}}
\KwOut{$(\mu,\Sigma)$}
\BlankLine

\tcp{Sample trajectories + rollout cost}
\For{$k=1$ \KwTo $N$ \textbf{in parallel}}{
$\mathbf U^k \sim \mathcal N(\mu,\Sigma)$\;
$\tau^k \gets \textsc{Rollout}(x_0, \Pi_{\mathrm{spline}} (\mathbf U^k))$\;
$c^k \gets \textsc{Cost}(\tau^k)$\;
}

$w^k \gets \mathrm{softmax}(-c^k/\lambda)$ \tcp*[r]{Eq.~\eqref{eq:mppi_weights}}

Compute $\bar\nabla_\mu J_\lambda,\ \bar\nabla_\Sigma J_\lambda$
\tcp*[r]{Eqs.~\eqref{eq:utility_grad_x}--\eqref{eq:utility_grad_S}}

$G \gets \lambda^{-1}\bar\nabla_\Sigma J_\lambda - \tfrac{\gamma}{2}\Sigma^{-1}$ \tcp*[r]{Eq.~\eqref{eq:structured_G_def}}

\tcp{NGD update (mean, covariance)}
$\mu \gets \mu - \eta_\mu\lambda^{-1}\Sigma\,\bar\nabla_\mu J_\lambda$\;
$\Sigma^{-1} \gets \Sigma^{-1} + 2\!\left(\eta_\Sigma\,G + \eta_\Sigma^2\,G\,\Sigma\,G\right)$ \tcp*[r]{Eq.~\eqref{eq:structured_ngd_update}}

\tcp{(Implementation) maintain covariance structure} %
\end{algorithm}

\subsection{Entropy-Constrained Covariance Update}
\label{sec:method_cov}
We update the search distribution \(\theta=(\mu,\Sigma)\) with the structured natural-gradient retraction \eqref{eq:structured_ngd_update}, which preserves \(\Sigma\succ0\) by construction. The entropy constraint enters this update only through the covariance direction. Since \(\nabla_\Sigma\mathcal H(\theta)=\tfrac12\Sigma^{-1}\) for a Gaussian, adding the constraint gradient to the cost-weighted direction \eqref{eq:utility_grad_S} gives,
\begin{equation}
G:=\lambda^{-1}\bar\nabla_\Sigma J_\lambda(\theta)-\tfrac{\gamma}{2}\Sigma^{-1}.
\label{eq:structured_G_def}
\end{equation}
The first term is the soft-min-weighted second-order Gaussian score, estimated from rollout costs without analytical Hessians. The entropy term alone increases the proposal entropy when \(0<a<2\), where \(a=\eta_\Sigma\gamma\). With the cost gradient set to zero, the update reduces to \(\Sigma^+=\Sigma/(1-a+a^2/2)\). We use \(\eta_\Sigma\le 0.1\) and cap \(\gamma\) at 10, so \(0\le a\le 1\). When entropy falls below \(\bar{\mathcal H}\), the dual update \eqref{eq:dual} increases \(\gamma\) for the next solve, up to \(\gamma_{\max}\).

The three covariance structures differ in the sparsity pattern of \(\Sigma\) and the matching direction \(G\). Full covariance captures correlations across all decision dimensions, including across spline knots and across joints, but requires factorizing an \(N_kN_u\times N_kN_u\) matrix each iteration. Block-diagonal across knots, \(\Sigma=\mathrm{blkdiag}(\Sigma_0,\dots,\Sigma_{N_k-1})\), decomposes the covariance update along the horizon into \(N_k\) independent \(N_u\times N_u\) updates, retaining within-knot joint correlations while dropping correlations across knots. Diagonal covariance drops all correlations and reduces the update to elementwise operations linear in the decision dimension \(N_kN_u\). In every case the covariance update and warm start are specialized and the sampling, reweighting, and mean update are unchanged.

\section{Experiments} \label{sec:experiments}
\begin{figure}[t]
  \centering
  \begin{subfigure}[t]{0.32\linewidth}
    \centering
    \includegraphics[width=\linewidth]{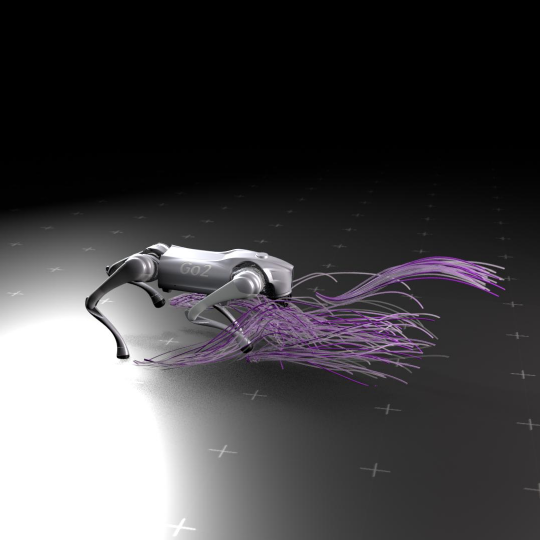}
  \end{subfigure}\hfill
  \begin{subfigure}[t]{0.32\linewidth}
      \centering
    \includegraphics[width=\linewidth]{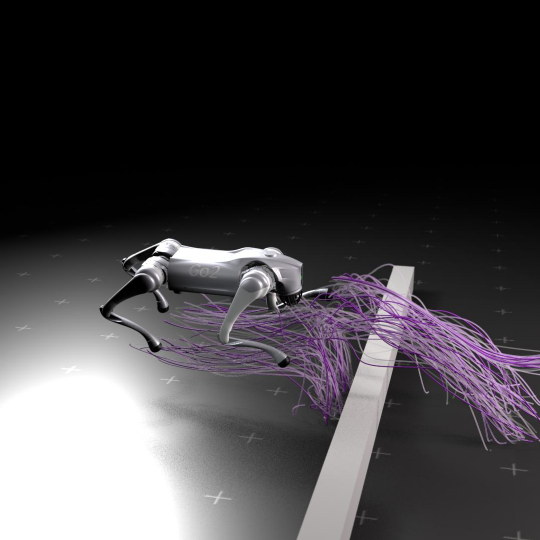}
  \end{subfigure}\hfill
  \begin{subfigure}[t]{0.32\linewidth}
    \centering
    \includegraphics[width=\linewidth]{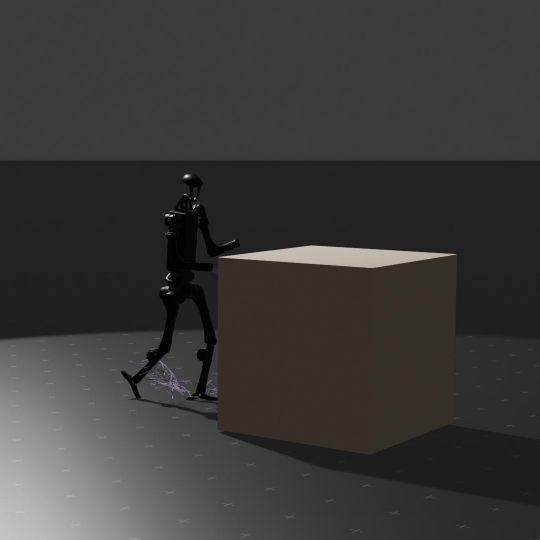}
  \end{subfigure}
  \caption{\textbf{Experiment screenshots.} Go2 sprint (left), Go2 hurdle (middle), and H1 push-box (right).}
  \label{fig:experiment_snapshots}
  \vspace{-10pt}
\end{figure}

We test Signal-MPC in a simulated Go2 sprint and in Go2 and H1 walking tasks with different rollout budgets and disturbance levels (Fig.~\ref{fig:experiment_snapshots}). We measure the effect of the entropy term and compare controllers under a common planning deadline. We then compare sampling controllers with pretrained PPO policies on hurdle clearance and box pushing, and run Signal-MPC on a physical Go2.

\begin{table*}[!t]
  \centering
  \begin{minipage}[t]{0.325\textwidth}
    \vspace{0pt}\centering
    \captionsetup{type=table}
    \resulttablefont\setlength{\tabcolsep}{2.5pt}
    \renewcommand{\arraystretch}{0.90}
    \caption{\textbf{Controller parameters.} The upper block lists Signal variants. Baseline entries below give $\sigma_0/\tau$. A dash denotes an unused parameter.}
    \label{tab:configurations}
    \begin{tabular}{@{}llccc@{}}
\toprule
Task & Variant & $\sigma_0/\tau$ & $\eta_\Sigma/\eta_\gamma$ & $\bar{\mathcal H}$ \\
\midrule
H1 & Signal & $.2/.05$ & $.03/1$ & 38 \\
 & Signal-BD & $.1/.05$ & $.03/.1$ & 23 \\
 & Signal-D & $.2/.05$ & $.1/.5$ & 19 \\
Go2 & Signal & $.3/.05$ & $.1/.5$ & 12 \\
 & Signal-BD & $.3/.05$ & $.1/.5$ & 24 \\
 & Signal-D & $.2/.05$ & $.1/.5$ & 12 \\
Hurdle & Signal & $.3/.05$ & $.1/.5$ & 24 \\
PushBox & Signal & $.2/.05$ & $.1/1$ & 19 \\
\bottomrule
\end{tabular}\\
\begin{tabular}{@{}lccc@{}}
\toprule
Task & MPPI & DIAL & CEM \\
\midrule
H1 & $.5/.05$ & $.5/.1$ & $.5/\text{--}$ \\
Go2 & $.3/.05$ & $.3/.05$ & $.3/\text{--}$ \\
Hurdle & $.3/.05$ & $.3/.05$ & $.3/\text{--}$ \\
PushBox & $.5/.05$ & $1/.05$ & $.7/\text{--}$ \\
\bottomrule
\end{tabular}\space{}\space{}
  \end{minipage}\hfill
  \begin{minipage}[t]{0.655\textwidth}
    \vspace{0pt}\centering
    \captionsetup{type=table}
    \resulttablefont\setlength{\tabcolsep}{3pt}
    \renewcommand{\arraystretch}{0.90}
    \caption{\textbf{Sample efficiency.} Success rates (\%) from 20 trials
    per method and rollout budget, with pointwise 95\% Wilson bounds (\%) in brackets. Best per robot/column in \textbf{bold}. Avg is the mean across the five budgets.}
    \label{tab:sample_efficiency}
    \begin{tabular}{@{}l *{5}{c} r@{}}
\toprule
  \textbf{Method} & $\mathbf{N{=}512}$ & $\mathbf{N{=}256}$ & $\mathbf{N{=}128}$ & $\mathbf{N{=}64}$ & $\mathbf{N{=}32}$ & \textbf{Avg} \\
  \midrule
  \multicolumn{7}{l}{\textit{Go2-walk}, $v_x^\star{=}0.8\,\mathrm{m/s}$} \\
  \midrule
  Signal    & 95 {[76,99]} & 80 {[58,92]} & 65 {[43,82]} & 10 {[3,30]} & 0 {[0,16]} & 50 \\
  Signal-D  & \textbf{100} {[84,100]} & \textbf{100} {[84,100]} & \textbf{85} {[64,95]} & \textbf{45} {[26,66]} & \textbf{5} {[1,24]} & \textbf{67} \\
  Signal-BD & \textbf{100} {[84,100]} & 90 {[70,97]} & 35 {[18,57]} & 5 {[1,24]} & 0 {[0,16]} & 46 \\
  MPPI      & 95 {[76,99]} & \textbf{100} {[84,100]} & \textbf{85} {[64,95]} & 35 {[18,57]} & \textbf{5} {[1,24]} & 64 \\
  DIAL      & 95 {[76,99]} & 60 {[39,78]} & 35 {[18,57]} & 10 {[3,30]} & 0 {[0,16]} & 40 \\
  CEM       & 10 {[3,30]} & 15 {[5,36]} & 25 {[11,47]} & 20 {[8,42]} & 0 {[0,16]} & 14 \\
  \midrule
  \multicolumn{7}{l}{\textit{H1-walk}, $v_x^\star{=}1.0\,\mathrm{m/s}$} \\
  \midrule
  Signal    & \textbf{90} {[70,97]} & \textbf{90} {[70,97]} & \textbf{95} {[76,99]} & \textbf{75} {[53,89]} & \textbf{40} {[22,61]} & \textbf{78} \\
  Signal-D  & 85 {[64,95]} & 85 {[64,95]} & 75 {[53,89]} & 65 {[43,82]} & 30 {[15,52]} & 68 \\
  Signal-BD & 70 {[48,85]} & 65 {[43,82]} & 45 {[26,66]} & 35 {[18,57]} & 0 {[0,16]} & 43 \\
  MPPI      & 70 {[48,85]} & 85 {[64,95]} & 55 {[34,74]} & 45 {[26,66]} & 15 {[5,36]} & 54 \\
  DIAL      & 50 {[30,70]} & 45 {[26,66]} & 25 {[11,47]} & 15 {[5,36]} & 5 {[1,24]} & 28 \\
  CEM       & 25 {[11,47]} & 25 {[11,47]} & 20 {[8,42]} & 20 {[8,42]} & 0 {[0,16]} & 18 \\
  \bottomrule
\end{tabular}\space{}
  \end{minipage}
\end{table*}

\subsection{Methodology}
\label{sec:methodology}

At each MPC tick, the controller replans from rollouts to track a forward-velocity target \(v_x^\star\), with no contact schedule or gait prior. The velocity command ramps as \(v_{\mathrm{des}}(t)=v_x^\star\min(t/T_{\mathrm{ramp}},1)\) with \(T_{\mathrm{ramp}}=1\)\,s. The walking cost uses \(x_{\mathrm{ref}}(t)=x_{\mathrm{ref}}(0)+t\,v_{\mathrm{des}}(t)\). For plotting, we integrate \(v_{\mathrm{des}}(t)\) to obtain the position reference. All simulations use MuJoCo XLA/MJX~\cite{mujoco_mjx_docs} for batched rollouts with a control period of \(\Delta t=0.02\)\,s. Each plan is a cubic spline with six knots on a 20-interval grid, and each rollout executes 21 control entries including the endpoint. The proposal dimension is therefore $d=72$ on Go2 and $114$ on H1. Hurdle and PushBox episodes last 6\,s.

For steady planning, we use $K=1$ update per solve by default and $K=2$ for sprint and hurdle. Table~\ref{tab:timing} lists $N\times K$ for each timing configuration. Each update evaluates $N$ trajectories, with $N=2048$ for hurdle and PushBox. We map sampled actions to joint targets and clip only the final actuator commands to their limits.\footnote{Go2 torque tasks use $k_p=30$ and $k_d=0.5$. H1 uses its native gains of $200/5$ for the hip, knee, and torso joints and $60/1.5$ for the ankle and arm joints.} Reported costs sum the negative canonical rewards, which are shared across methods within each task, and planning uses horizon averages.\footnote{Go2 walking penalizes squared position, upright-direction, pitch, pitch-rate, yaw, planar-velocity, yaw-rate, height, and joint-pose errors with weights 0.3, 0.5, 1.0, 0.6, 0.3, 1, $(\pi/180)^2$, 5, and 0.1. H1 walking uses weights of 0.1 on position, 0.5 on upright direction, 0.1 on yaw, 1 on planar velocity, $(\pi/180)^2$ on yaw rate, 0.5 on height, and 0.01 on normalized squared torque.}

Table~\ref{tab:configurations} gives the initial knot-space spread $\sigma_0$, temperature coefficient $\tau$, step sizes $\eta_\Sigma,\eta_\gamma$, and entropy target $\bar{\mathcal H}$ (nats). We use the same walking parameters across rollout budgets. Sprint and hurdle use the Go2 walking baseline spreads and temperatures. PushBox uses task-specific optimizer settings and a shared box-velocity cost weight of 0.25. All Signal-MPC variants, MPPI, and DIAL set the temperature to \(\tau\) times the batch standard deviation of the horizon-average rollout rewards. CEM selects rollouts by cost rank and has no temperature parameter. Signal variants use $\eta_\mu=1$, $\gamma_0=1$, $\gamma_{\max}=10$, and $\Sigma_0=\sigma_0^2I$. On H1, the full-matrix variant updates the full covariance matrix but shifts only the marginal variances between solves. With one steady update per cycle, it typically samples from a diagonal Gaussian.

The variants in Table~\ref{tab:sample_efficiency} also use different entropy targets and step sizes. The full-matrix variant uses transport on Go2 and PushBox. On H1 at \(N=128\), transport and marginal interpolation give 23/30 and 26/30 successes for the full variant, and 2/30 and 28/30 for the diagonal variant. DIAL restarts its knot spread at $\sigma_j=\sigma_0(0.9)^{-j}$ for each solve and halves it between updates. Our diagonal CEM baseline follows Hydrax~\cite{kurtz2024hydrax}. It refits to the best $\min(N,\max(5,\operatorname{round}(N/16)))$ samples with a standard-deviation floor of $0.05$ and $\lfloor 0.1N\rfloor$ initial-spread samples. CEM warm-starts its mean and resets its spread each cycle.

Unless otherwise stated, solid lines show the median over random seeds
and shaded regions show the interquartile range (IQR). All plots share the legend,
\textcolor{signalcolor}{\textbf{Signal-MPC (ours)}},
\textcolor{mppicolor}{\textbf{MPPI}~\cite{2016WilliamsMPPI}},
\textcolor{dialcolor}{\textbf{DIAL-MPC}~\cite{dial-mpc}},
\textcolor{cemcolor}{\textbf{CEM}~\cite{cem}}, and
\textcolor{ppocolor}{\textbf{PPO}~\cite{schulman2017proximal}}.

\begin{figure*}[t]
  \centering
  \begin{subfigure}[t]{0.32\textwidth}
    \centering
    \includegraphics[width=\linewidth]{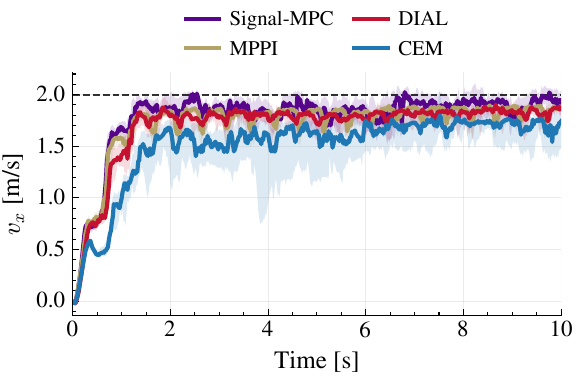}
    \caption{$v_x$ tracking ($v_x^\star$=2.0).}
    \label{fig:explore_vx}
  \end{subfigure}\hfill
  \begin{subfigure}[t]{0.32\textwidth}
    \centering
    \includegraphics[width=\linewidth]{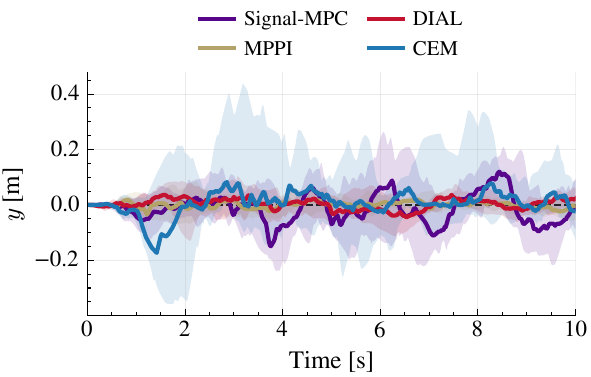}
    \caption{Lateral drift $y$ ($y^\star{=}0$).}
    \label{fig:explore_y}
  \end{subfigure}\hfill
  \begin{subfigure}[t]{0.32\textwidth}
    \centering
    \includegraphics[width=\linewidth]{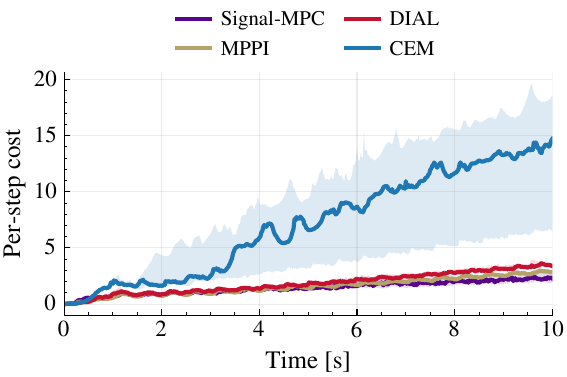}
    \caption{Running cost.}
    \label{fig:explore_cost}
  \end{subfigure}

  \caption{\textbf{Go2 sprint without a gait prior.} Forward velocity, lateral drift, and running cost for a commanded speed of \(2.0\,\mathrm{m/s}\). Curves show the median and interquartile range over 20 trials per method, with 2048 rollouts per update and two updates per steady control cycle.}
  \label{fig:exploration_sprint}
\end{figure*}

\subsection{Sprint Without a Gait Prior}
\label{sec:explore}
The sprint task commands \(v_x^\star=2.0\,\mathrm{m/s}\) while holding \(y^\star=0\). Signal-MPC reaches the highest forward speed (Fig.~\ref{fig:exploration_sprint}). Its running cost is similar to MPPI's and lower than DIAL's and CEM's.

\subsection{Reduced Rollout Budget}
\label{sec:sampleeff}

We next study performance under a reduced rollout budget on the two walking tasks also used in Sec.~\ref{sec:robust}. Go2-Walk commands
\(v_x^\star{=}0.8\,\mathrm{m/s}\) for \SI{10}{\second} and H1-Walk commands
\(v_x^\star{=}1.0\,\mathrm{m/s}\) for \SI{8}{\second}. A trial fails if
\(x_T<4.0\,\mathrm{m}\), \(|y_T|>1.0\,\mathrm{m}\), or the base height
falls below \(0.1\,\mathrm{m}\). We lower the budget from the default of 2048 rollouts per update to as few as 32, with each method's other settings fixed.

On H1, Signal-MPC with the full-matrix update has the highest observed success rate at all five rollout budgets (Table~\ref{tab:sample_efficiency}). Its average is 78\%, compared with 54\% for MPPI. At $N=64$, it succeeds in 15 of 20 trials and MPPI in 9 of 20. On Go2, the diagonal variant has the highest average success among the Signal-MPC variants, 67\%, compared with 64\% for MPPI. At $N=64$, they succeed in 9 and 7 of 20 trials.

\begin{figure}[t]
    \centering
    \includegraphics[width=\linewidth]{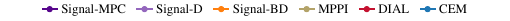}\par
    \begin{subfigure}[t]{0.49\linewidth}
      \centering

      \includegraphics[width=\linewidth]{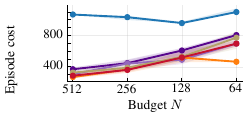}
      \caption{Go2-Walk episode cost.}
      \label{fig:sprint_cost_vsN}
    \end{subfigure}\hfill
    \begin{subfigure}[t]{0.49\linewidth}
      \centering
      \includegraphics[width=\linewidth]{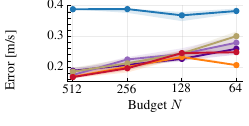}
      \caption{Go2-Walk tracking error.}
      \label{fig:sprint_vxerr_vsN}
    \end{subfigure}

    \vspace{0.4em}
    \begin{subfigure}[t]{0.49\linewidth}
      \centering
      \includegraphics[width=\linewidth]{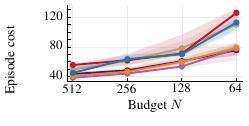}
      \caption{H1-Walk episode cost.}
      \label{fig:h1_cost_vsN}
    \end{subfigure}\hfill
    \begin{subfigure}[t]{0.49\linewidth}
      \centering
      \includegraphics[width=\linewidth]{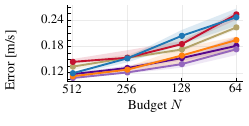}
      \caption{H1-Walk tracking error.}
      \label{fig:h1_vxerr_vsN}
    \end{subfigure}

    \caption{\textbf{Reduced rollout budget $N$}, on
    the Go2 quadruped (top) and the full-body 19-DoF H1 humanoid (bottom).
    Among successful trials, median and IQR of episode cost and velocity-tracking error over seeds. Successful-trial counts are those in Table~\ref{tab:sample_efficiency}.
    }
    \label{fig:sprint_sampleeff_successonly}
  \end{figure}

Figure~\ref{fig:sprint_sampleeff_successonly} summarizes successful trials. On both robots at $N=64$ and $N=128$, the full-matrix and diagonal Signal-MPC variants have lower median velocity errors than MPPI. On H1, both also have lower median episode costs at every plotted budget.

\subsection{Robustness to External Disturbances}

\label{sec:robust}
\begin{figure}[t]
\centering
\includegraphics[width=\linewidth]{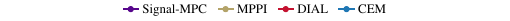}\par
\begin{subfigure}[t]{0.49\linewidth}
  \centering
  \includegraphics[width=\linewidth]{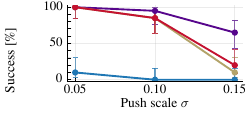}
  \caption{Go2-Walk success rate vs.\ $\sigma$.}
  \label{fig:robust_success_go2}
\end{subfigure}\hfill
\begin{subfigure}[t]{0.49\linewidth}
  \centering
  \includegraphics[width=\linewidth]{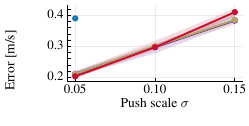}
  \caption{Go2-Walk tracking error vs.\ $\sigma$.}%
  \label{fig:robust_trackingerror_go2}
\end{subfigure}

\vspace{0.6em}

\begin{subfigure}[t]{0.49\linewidth}
  \centering
  \includegraphics[width=\linewidth]{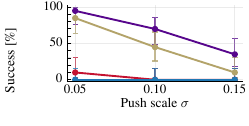}
  \caption{H1-Walk success rate vs.\ $\sigma$.}
  \label{fig:robust_success_h1}
\end{subfigure}\hfill
\begin{subfigure}[t]{0.49\linewidth}
  \centering
  \includegraphics[width=\linewidth]{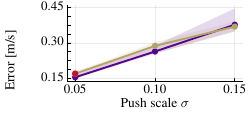}
  \caption{H1-Walk tracking error vs.\ $\sigma$.}%
  \label{fig:robust_trackingerror_h1}
\end{subfigure}
\caption{\textbf{Robustness to velocity-space disturbances} on Go2 (top) and H1 (bottom). Zero-mean Gaussian noise (standard deviation $\sigma$) is injected before each physics step. Error bars show pointwise 95\% Wilson intervals for success rates across 20 trials at each disturbance level. The velocity-error curves include only the successful trials counted below. Successes out of 20 at \(\sigma=0.05/0.10/0.15\): Signal-MPC 20/19/13 (Go2) and 19/14/7 (H1); MPPI 20/17/2, 17/9/2; DIAL 20/17/4, 2/0/0; CEM 2/0/0, 0/0/0.}
\label{fig:robust_velpush}
\end{figure}

Before each 20\,ms physics step, we add \(\delta\dot{\mathbf q}_{\mathrm{base}}\sim\mathcal N(\mathbf 0,\sigma^2\mathbf I_6)\) to the simulated robot's six-dimensional base velocity (m/s and rad/s). The planner uses an undisturbed model. We fix \(N=2048\), run 20 trials per method and scale, and use the same success rule and conditional tracking error \(\lvert v_x-v_x^\star\rvert\). The sweep covers \(\sigma\in\{0.05,0.10,\ldots,0.30\}\). At \(\sigma\ge0.20\) the only success is one DIAL trial on Go2 at \(\sigma=0.20\), so Fig.~\ref{fig:robust_velpush} shows \(\sigma\le0.15\).
Signal-MPC has the highest success rate at $\sigma=0.10$ and $\sigma=0.15$ on both robots (Fig.~\ref{fig:robust_success_go2},~\ref{fig:robust_success_h1}). At $\sigma=0.15$, it succeeds in 13 of 20 Go2 trials and 7 of 20 H1 trials, and MPPI succeeds in 2 of 20 on each robot. The comparison with $\gamma=0$ in Sec.~\ref{sec:entropy_ablation} tests whether the entropy term improves disturbance tolerance under the same controller settings.

\subsection{Controlled Entropy Ablations and Tracking}
\label{sec:entropy_ablation}
\label{sec:entropy_diagnostics}
We compare Signal-MPC's adaptive entropy multiplier with $\gamma=0$ and positive fixed penalties. To hold $\gamma=0$ throughout a trial, we set $\gamma_0=\eta_\gamma=0$. We also test weighted-moment covariance updates with eigenvalue floors. MPPI provides a separate sampling baseline.

\begin{table}[t]
\centering
\resulttablefont\renewcommand{\arraystretch}{0.90}
\setlength{\tabcolsep}{3pt}
\caption{\textbf{Entropy ablations.} Successes out of 30 seeds, with 95\% Wilson percentage bounds in brackets. H1 uses $N=64$ and $128$. Go2 uses $N=2048$ and disturbance scale $\sigma=0.10$. Moment rows specify variance floors, and the matched floor is the geometric-mean variance implied by $\bar{\mathcal H}$ (0.114 on H1, 0.082 on Go2).}
\label{tab:entropy_ablation}
\begin{tabular}{@{}lccc@{}}
\toprule
Method & H1, 64 & H1, 128 & Go2, 0.10 \\
\midrule
Signal-MPC (ours) & 23 [59,88] & 29 [83,99] & 30 [89,100] \\
$\gamma=0$ & 1 [1,17] & 0 [0,11] & 0 [0,11] \\
Fixed $\gamma=0.1$ & 2 [2,21] & 0 [0,11] & 0 [0,11] \\
Fixed $\gamma=1$ & 4 [5,30] & 9 [17,48] & 0 [0,11] \\
Fixed $\gamma=2$ & 14 [30,64] & 13 [27,61] & 9 [17,48] \\
Fixed $\gamma=3$ & 23 [59,88] & 29 [83,99] & 0 [0,11] \\
Fixed $\gamma=5$ & 18 [42,75] & 28 [79,98] & 0 [0,11] \\
Moment $10^{-4}$ & 0 [0,11] & 0 [0,11] & 0 [0,11] \\
Moment $10^{-3}$ & 0 [0,11] & 0 [0,11] & 0 [0,11] \\
Moment $10^{-2}$ & 0 [0,11] & 0 [0,11] & 0 [0,11] \\
Moment, matched & 14 [30,64] & 13 [27,61] & 26 [70,95] \\
MPPI & 10 [19,51] & 15 [33,67] & 22 [56,86] \\
\bottomrule
\end{tabular}\space{}
\end{table}

With covariance adaptation and terminal reset held fixed, removing the entropy term reduced H1 successes from 23/30 to 1/30 at $N=64$ and from 29/30 to 0/30 at $N=128$. On disturbed Go2, successes fell from 30/30 to 0/30. Fixed $\gamma=3$ matched adaptive $\gamma$ on H1 and succeeded in 0/30 Go2 trials. Every tested fixed penalty or variance floor fell short of adaptive $\gamma$ on at least one robot (Table~\ref{tab:entropy_ablation}).

In all but one configuration, the entropy target is one or two times the number of actuators (Table~\ref{tab:configurations}). To test a common rule, we set the target to twice the actuator count on each robot. The adaptive controller then succeeded in 23/30 H1 trials at $N=64$, 29/30 at $N=128$, and 25/30 on disturbed Go2. In a separate H1 test at $N=128$, we multiplied the geometric standard deviation implied by the target by 0.75, 1.0, and 1.25. Success counts were 11/30, 30/30 (nominal target), and 12/30, respectively. On H1 at $N=128$, with terminal reset standard deviations of
$0.5\sigma_0$ and $\sigma_0$, adaptive $\gamma$ gave 14/30 and 26/30 (nominal reset), and $\gamma=0$ gave 0/30 and 2/30. Including failed trials, the median final forward position on disturbed Go2 was 6.19\,m with the adaptive multiplier, 1.63\,m with $\gamma=0$, and 6.14\,m for MPPI, with falls in 0, 30, and 6 of 30 trials, respectively. On H1 at \(N=128\), the corresponding values were 7.32, 6.22, and 7.26\,m, with 0, 30, and 12 falls.

\begin{figure}[t]
\centering
\includegraphics[width=3.4in]{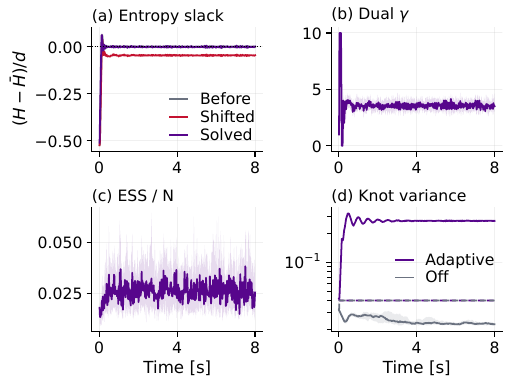}
\caption{\textbf{Entropy tracking and exploration during H1 walking} at $N=128$ over 30 paired trials. Lines and bands show medians and interquartile ranges. (a) Entropy slack $(\mathcal H-\bar{\mathcal H})/d$ before shifting, after shifting, and after solving. (b) Lagrange multiplier $\gamma$. (c) Normalized ESS, $1/(N\sum_k(w^k)^2)$. (d) Mean marginal variance at the first (solid) and terminal (dashed) spline knots, for the adaptive multiplier (purple) and $\gamma=0$ (gray). The other panels show the adaptive multiplier.}
\label{fig:mechanism_diagnostics}
\end{figure}

Figure~\ref{fig:mechanism_diagnostics} reports entropy slack, the Lagrange multiplier, normalized effective sample size (ESS), and marginal variances for matched H1 walks at $N=128$ with the adaptive entropy multiplier and with $\gamma=0$, including successful and failed trials. The median geometric standard deviation was 4.4\% below target after the shift and 0.02\% below after the solve, with a post-solve fifth percentile 1.7\% below. Entropy was below target in 51.1\% of proposals before the shift, 99.3\% after the shift, and 50.9\% after the solve. With one steady update per cycle, the planner samples from the post-shift proposal. The first-knot variances are larger with the adaptive multiplier than with $\gamma=0$ under the same terminal reset. The normalized ESS remains small, indicating concentrated rollout weights.

We observed nondeterministic GPU execution in JAX/MJX: the same compiled function returned different rollout rewards for identical inputs and the same PRNG key. To quantify this run-to-run variation, we repeated the adaptive H1 experiment four times on the same 30 seeds, obtaining 21--27 successes at \(N=64\) and 27--29 at \(N=128\).

\subsection{Planner Performance Under a 20\,ms Deadline}
\label{sec:matched_timing}

We measure planner latency on an RTX 5080/i7-14700K workstation. Every method has a 20\,ms deadline per steady cycle, which covers the shift, solve, command extraction, and host transfer and excludes JIT compilation, initialization, simulator stepping, and logging. A late solve is discarded and the previous command is held. Deployment runs asynchronously, but we time each cycle synchronously here to isolate the planner.

We vary the rollout count $N$ and the number of updates $K$ under a 20\,ms planning deadline, keeping all other controller parameters fixed at their Table~\ref{tab:configurations} values. Table~\ref{tab:timing} reports latency and success for each allocation. On H1, all methods use the same two allocations, $128\times1$ and $256\times1$.

\begin{table*}[t]
\centering
\resulttablefont\renewcommand{\arraystretch}{0.90}
\setlength{\tabcolsep}{2.5pt}
\setlength{\aboverulesep}{0.3ex}
\setlength{\belowrulesep}{0.3ex}
\caption{\textbf{Planner latency and success under a 20\,ms deadline.} Bold marks the allocation with the most successes among those shown for each method and task, breaking ties by lower all-trial mean cost and then lower steady p95 latency. Successes are out of 30, with 95\% Wilson percentage bounds in brackets. Cost is the all-trial mean canonical cost, Init.\ the median initialization time, 50/95/99 the pooled steady latency percentiles, and Miss the percentage of steady deadlines missed.}
\label{tab:timing}
\begin{tabular}{@{}lcccccccccccc@{}}
\toprule
 & \multicolumn{6}{c}{H1} & \multicolumn{6}{c}{Go2} \\
\cmidrule(lr){2-7}\cmidrule(l){8-13}
Method & $N\times K$ & Success & Cost & \shortstack{Init.\\{[ms]}} & \shortstack{50/95/99\\{[ms]}} & \shortstack{Miss\\{[\%]}} & $N\times K$ & Success & Cost & \shortstack{Init.\\{[ms]}} & \shortstack{50/95/99\\{[ms]}} & \shortstack{Miss\\{[\%]}} \\
\midrule
Signal & $128\times1$ & 28 [79,98] & 88.4 & 129.5 & 13.8/14.1/14.4 & 0.008 & $512\times1$ & 30 [89,100] & 345.1 & 92.9 & 10.4/10.7/10.9 & 0.000 \\
 & $\boldsymbol{256\times1}$ & \textbf{30 [89,100]} & \textbf{49.8} & \textbf{133.6} & \textbf{14.3/14.7/14.9} & \textbf{0.000} & $\boldsymbol{1024\times1}$ & \textbf{30 [89,100]} & \textbf{319.8} & \textbf{106.6} & \textbf{11.9/12.2/12.4} & \textbf{0.000} \\
\midrule
Signal-D & $128\times1$ & 25 [66,93] & 138.7 & 103.4 & 11.7/12.1/12.3 & 0.000 & $512\times1$ & 30 [89,100] & 304.7 & 75.4 & 8.7/9.1/9.3 & 0.000 \\
 & $\boldsymbol{256\times1}$ & \textbf{26 [70,95]} & \textbf{78.9} & \textbf{109.1} & \textbf{12.2/12.6/12.8} & \textbf{0.000} & $\boldsymbol{1024\times1}$ & \textbf{30 [89,100]} & \textbf{246.3} & \textbf{89.4} & \textbf{10.2/10.6/10.8} & \textbf{0.000} \\
\midrule
Signal-BD & $128\times1$ & 13 [27,61] & 334.1 & 105.3 & 11.8/12.2/12.4 & 0.000 & $512\times1$ & 28 [79,98] & 287.6 & 76.7 & 8.7/9.2/9.4 & 0.000 \\
 & $\boldsymbol{256\times1}$ & \textbf{21 [52,83]} & \textbf{159.8} & \textbf{110.0} & \textbf{12.4/12.8/12.9} & \textbf{0.000} & $\boldsymbol{1024\times1}$ & \textbf{30 [89,100]} & \textbf{247.1} & \textbf{90.6} & \textbf{10.2/10.8/10.9} & \textbf{0.000} \\
\midrule
MPPI & $128\times1$ & 15 [33,67] & 222.9 & 104.0 & 10.9/11.1/11.3 & 0.000 & $512\times1$ & 30 [89,100] & 307.8 & 74.2 & 8.1/8.2/8.3 & 0.000 \\
 & $\boldsymbol{256\times1}$ & \textbf{19 [46,78]} & \textbf{159.2} & \textbf{109.3} & \textbf{11.4/11.6/11.8} & \textbf{0.000} & $\boldsymbol{1024\times1}$ & \textbf{30 [89,100]} & \textbf{267.5} & \textbf{88.8} & \textbf{9.5/9.7/9.8} & \textbf{0.000} \\
\midrule
DIAL & $\boldsymbol{128\times1}$ & \textbf{9 [17,48]} & \textbf{282.5} & \textbf{101.7} & \textbf{10.9/11.1/11.2} & \textbf{0.000} & $512\times1$ & 28 [79,98] & 291.0 & 74.2 & 8.1/8.2/8.4 & 0.000 \\
 & $256\times1$ & 8 [14,44] & 221.5 & 106.5 & 11.4/11.6/11.8 & 0.000 & $512\times2$ & 27 [74,97] & 131.5 & 74.4 & 15.7/15.9/16.0 & 0.000 \\
 & -- & -- & -- & -- & -- & -- & $\boldsymbol{1024\times1}$ & \textbf{29 [83,99]} & \textbf{256.8} & \textbf{88.6} & \textbf{9.5/9.7/9.8} & \textbf{0.000} \\
\midrule
CEM & $128\times1$ & 8 [14,44] & 360.6 & 104.1 & 11.7/12.1/12.3 & 0.000 & $512\times1$ & 5 [7,34] & 1531.6 & 75.1 & 8.4/9.0/9.1 & 0.000 \\
 & $\boldsymbol{256\times1}$ & \textbf{10 [19,51]} & \textbf{346.6} & \textbf{109.9} & \textbf{12.2/12.6/12.8} & \textbf{0.000} & $\boldsymbol{512\times2}$ & \textbf{28 [79,98]} & \textbf{292.0} & \textbf{75.4} & \textbf{16.6/17.0/17.2} & \textbf{0.000} \\
 & -- & -- & -- & -- & -- & -- & $1024\times1$ & 2 [2,21] & 1645.0 & 88.9 & 9.9/10.3/10.5 & 0.000 \\
\bottomrule
\end{tabular}\space{}
\end{table*}

On H1 at 256 rollouts and one update per cycle, full-matrix Signal-MPC had a median planner latency of 14.3\,ms, 2.9\,ms more than MPPI's 11.4\,ms. Its p99 latency was 14.9\,ms and it missed no deadlines. It completed 30/30 trials, compared with 19/30 for MPPI at the same allocation. On Go2, all Signal-MPC variants and MPPI completed 30/30 trials within the deadline at their best observed allocations.

\begin{figure}[t]
  \centering
  \includegraphics[width=\linewidth]{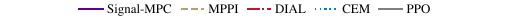}\par
  \begin{subfigure}[t]{0.49\linewidth}
    \includegraphics[width=\linewidth]{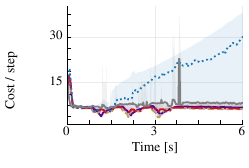}
    \caption{Go2-Hurdle running cost.}\label{fig:rl_hurdle_cost}
  \end{subfigure}\hfill
  \begin{subfigure}[t]{0.49\linewidth}
    \includegraphics[width=\linewidth]{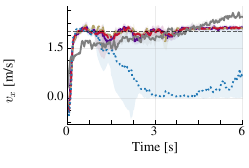}
    \caption{Go2-Hurdle forward velocity ($v_x^\star{=}2.0\,\mathrm{m/s}$).}\label{fig:rl_hurdle_vx}
  \end{subfigure}
  \begin{subfigure}[t]{0.49\linewidth}
    \includegraphics[width=\linewidth]{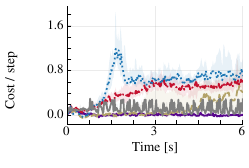}
    \caption{H1-PushBox running cost.}\label{fig:rl_h1_cost}
  \end{subfigure}\hfill
  \begin{subfigure}[t]{0.49\linewidth}
    \includegraphics[width=\linewidth]{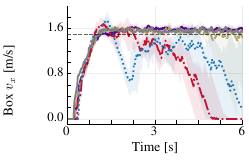}
    \caption{H1-PushBox box velocity ($v_x^\star{=}1.5\,\mathrm{m/s}$).}\label{fig:rl_h1_vx}
  \end{subfigure}
\caption{\textbf{Sampling MPC and PPO on contact tasks.}
Each MPC method uses 30 trials on Go2-Hurdle and 20 trials on H1-PushBox. PPO uses three independently trained policies per task, with one evaluation per policy. Curves show all-trial medians and interquartile ranges, using canonical task costs. Go2-Hurdle passages out of 30 were 30 for Signal-MPC, MPPI, and DIAL and 11 for CEM.}
  \label{fig:rl}
  \vspace{-10pt}
  \end{figure}

\subsection{Contact-Rich Locomotion and Manipulation}
\label{sec:rl}
We compare Signal-MPC with MPPI, DIAL-MPC, CEM, and Proximal Policy Optimization (PPO)~\cite{schulman2017proximal} on two contact-rich tasks. In \textbf{Go2-Hurdle}, the quadruped clears obstacles while tracking \(2.0\,\mathrm{m/s}\). A passage requires all feet to clear each obstacle within its lateral span. In \textbf{H1-PushBox}, the humanoid tracks \(1.5\,\mathrm{m/s}\) while pushing a \(30\,\mathrm{kg}\) box, approximately \(58\%\) of its body mass. PPO outputs per-step joint actions and is trained offline using three independent seeds, without a contact schedule or reference motion. All methods are evaluated using the same canonical running-cost metric.

On H1-PushBox, Signal-MPC had the lowest mean episode cost among the sampling methods (Fig.~\ref{fig:rl}), 9.7 versus 68.3 for MPPI across 20 trials per method. On Go2-Hurdle, Signal-MPC, MPPI, and DIAL each cleared every obstacle in 30/30 trials at similar costs. With $\gamma=0$, mean PushBox cost rose to 639.2 and box travel fell from 8.54\,m to 1.91\,m. On Hurdle, Signal-MPC cleared the full course in 0/30 trials at $\gamma=0$. Signal-MPC optimized online without policy training and achieved costs comparable to those of the evaluated PPO policies on both tasks.

\subsection{Real-World Deployment}
\label{sec:realworld}
\begin{figure}[t]
  \centering

  \begin{subfigure}[t]{\linewidth}
    \centering
    \includegraphics[width=\linewidth, clip]{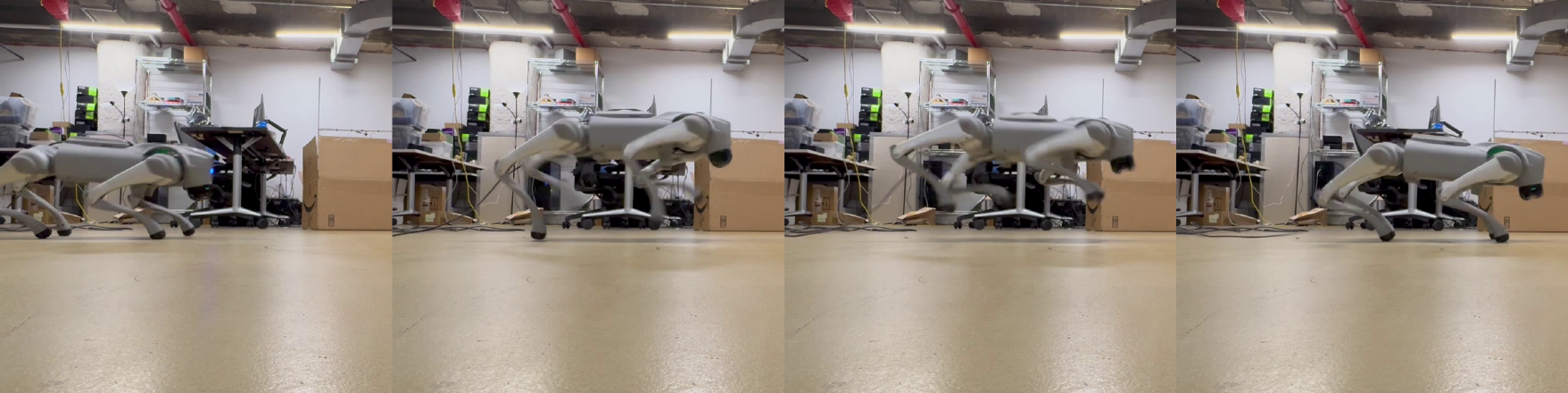}
    \caption{Signal-MPC on our Unitree Go2 hardware platform.}
    \label{fig:go2_hardware}
  \end{subfigure}

  \vspace{0.35em}

  \begin{subfigure}[t]{0.49\linewidth}
    \centering
    \includegraphics[width=\linewidth]{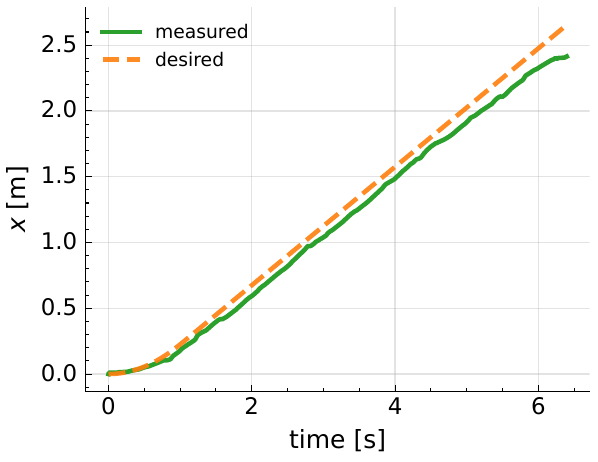}
    \caption{Real-world position tracking.}
    \label{fig:real_tracking_x}
  \end{subfigure}\hfill
  \begin{subfigure}[t]{0.49\linewidth}
    \centering
    \includegraphics[width=\linewidth]{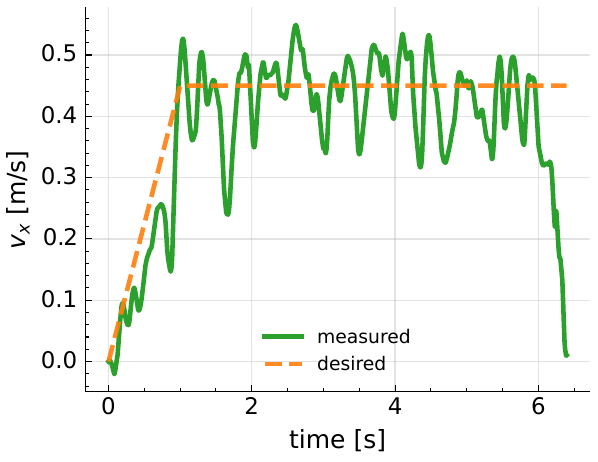}
    \caption{Real-world velocity tracking.}
    \label{fig:real_tracking_vx}
  \end{subfigure}

  \vspace{0.15em}
  \caption{\textbf{Real-world deployment} on a Unitree Go2 using onboard state estimation and a velocity-only command interface, without gait templates.
}
  \label{fig:real_world}
  \vspace{-10pt}
\end{figure}

We deploy full-matrix Signal-MPC on a physical Go2 using a 500\,Hz contact-aided invariant EKF~\cite{hartley2019contactaidedinvariantextendedkalman} and the same ramped velocity command. In one trial, it tracked a forward-velocity command that ramped to 0.45\,m/s (Fig.~\ref{fig:real_world}). From the end of the command ramp to the end of the trial (1.0--6.4\,s), the mean forward speed was 0.417\,m/s against a target of 0.45\,m/s, with a mean absolute tracking error of 0.070\,m/s. The controller used onboard state estimates throughout and required no external motion capture. With 2048 rollouts and one update per cycle, the planner ran at 40--47\,Hz on an RTX 4080 and an i9-13900HX CPU. Section~\ref{sec:matched_timing} reports planner latency on a separate workstation.

\section{Conclusion and Future Work} \label{sec:conclusion}
Signal-MPC updates the Gaussian mean and covariance from MPPI's cost-weighted rollouts and carries an entropy multiplier across planning cycles.  In simulation, the full-matrix update achieves the highest H1 walking success rate at each tested rollout budget, averaging 78\% versus 54\% for MPPI. With the covariance update and terminal reset held fixed, removing the entropy term cuts H1 walking success from 23/30 to 1/30.  A Unitree Go2 trial demonstrates real-world deployment with onboard state estimation.
We note that H1 walking success depends on the entropy target. Future work will study automatic target selection, multimodal proposals for contact-rich tasks, and repeated hardware trials under tighter deadlines.

\clearpage
\appendices
\section{Simulation Protocol and Implementation Details}
\label{app:reproducibility}

Table~\ref{tab:protocol} gives the simulation budgets and trial counts
for Sec.~\ref{sec:experiments}. Trials start from a fixed pose.
Seeds vary the optimizer samples and, in disturbed walking, the
velocity increments. Appendices~\ref{app:estimator}--\ref{app:signalmpc}
describe the physical Go2 trial.

\begin{table}[!ht]
\centering\footnotesize
\caption{\textbf{Simulation protocol for sampling controllers.}
$T$ counts executed control steps, $N$ counts rollouts per update,
$K$ counts steady updates per solve, and $n$ counts trials per method
and condition. Both robots use the budget sweep
$\mathcal B=\{32,64,128,256,512\}$.}
\label{tab:protocol}
\setlength{\tabcolsep}{4pt}
\begin{tabular*}{\linewidth}{@{\extracolsep{\fill}}lrrrr@{}}
\toprule
Experiment & $T$ & $N$ & $K$ & $n$ \\
\midrule
Go2 sprint & 500 & 2048 & 2 & 20 \\
Go2 walking & 500 & $\mathcal B$ & 1 & 20 \\
H1 walking & 400 & $\mathcal B$ & 1 & 20 \\
Go2 disturbed walking & 500 & 2048 & 1 & 20 \\
H1 disturbed walking & 400 & 2048 & 1 & 20 \\
\midrule
H1 entropy and sensitivity & 400 & 64, 128 & 1 & 30 \\
Go2 entropy, $\sigma=0.10$ & 500 & 2048 & 1 & 30 \\
H1 deadline & 400 & 128, 256 & 1 & 30 \\
Go2 deadline & 500 & 512, 1024 & 1 & 30 \\
Go2 deadline, DIAL and CEM & 500 & 512 & 2 & 30 \\
\midrule
Go2-Hurdle & 300 & 2048 & 2 & 30 \\
H1-PushBox & 300 & 2048 & 1 & 20 \\
\bottomrule
\end{tabular*}
\end{table}

\subsection{Time discretization, commands, and disturbances}
The interval counts $H_{\mathrm{node}}=5$ and $H_{\mathrm{sample}}=20$
give six knots and 21 controls on a $0.4$\,s grid. Each control,
including the endpoint, advances the model by 20\,ms. Initialization
uses ten updates. A normalized action $a_j$ maps to the joint target
\begin{equation}
q_j^{\mathrm{tar}}=q_j^{\min}+\tfrac12(a_j+1)
(q_j^{\max}-q_j^{\min}).
\label{eq:action_map}
\end{equation}
Here $q_j^{\min}$ and $q_j^{\max}$ specify a task-dependent command
range that can differ from the mechanical limits. The sampled knots and interpolated
actions may lie outside $[-1,1]$. In torque mode we clip
$\tau_j=k_{p,j}(q_j^{\mathrm{tar}}-q_j)-k_{d,j}\dot q_j$
to the actuator limits. On Go2-Hurdle we clip $q_j^{\mathrm{tar}}$
to the command range and send the resulting target $q_j^{\mathrm{cmd}}$
to a position actuator. The entropy in \eqref{eq:gaussian_entropy} is measured
in knot space, before mapping and clipping.

Before each executed step in disturbed walking, we add independent
Gaussian increments to the six free-base velocities. Their standard
deviations are $\sigma$\,m/s for translation and $\sigma$\,rad/s for
rotation. Planning uses nominal dynamics without knowledge of future
disturbances.

\subsection{Evaluation and planning costs}
For planning only, all four sampling controllers add $3y^2$ per
sprint step (Fig.~\ref{fig:exploration_sprint})
and $0.25(v_{\mathrm{box},x}-v_{\mathrm{des}}(t))^2$ per PushBox step,
where $v_{\mathrm{box},x}$ is the box's forward velocity in the world frame.

\emph{Walking and PushBox.}
Section~\ref{sec:methodology} gives the walking cost weights.
Go2 tracks a point $0.285$\,m ahead of the base in the body
frame and wraps the yaw error. The pitch and pitch-rate weights
include internal factors of $5$ and $2$. H1 normalizes each
torque by its actuator limit. PushBox sets the
position weight to zero, reduces the upright weight to $0.01$, and
adds a contact reward with weight $0.05$. Gait and foot-airtime
terms have zero weight in these experiments.

\emph{Go2-Hurdle.}
The controller skips the ramp in Sec.~\ref{sec:methodology} and
commands $2$\,m/s from the first step. The position term tracks the
same body point as in walking against the world-frame reference
$(8+2t,0,0.33)$\,m, with $t$ in seconds from the first step. The weights on squared
position, upright-direction, yaw, joint-pose, planar body-velocity,
yaw-rate, and height errors are $0.1$, $1$, $1$, $0.14$, $2$,
$0.1(\pi/180)^2$, and $0.3$, respectively.
The cost also includes
\[
  0.1\sum_j \left[\max\!\left(
    q_j^{\mathrm{cmd}}\dot q_j/160,0\right)\right]^2 ,
\]
where $\dot q_j$ is the joint velocity after the model step.

The hurdles are $0.1$\,m high and $0.1$\,m thick, with centers
at $x=2,4,6$\,m. Foot and base clearance rewards have weights
$3.8$ and $4$. Each contact within $0.24$\,m of a hurdle center
along $x$, at $0.01<z<0.19$\,m and a separation of at most
$1$\,mm, costs $15$. Each step with $|y|>2$\,m costs $100$.

To score passage, we interpolate each foot center's first forward
crossing of each hurdle's center plane. All crossings must lie within
the lateral span ($|y|\le1.5$\,m). At the end of the episode each
foot sphere must lie entirely beyond the far face of every hurdle.
A base height below $0.1$\,m or a nonfinite state counts as failure.
Contact is allowed. We record vertical clearance separately.

\begin{table*}[!t]
\begin{minipage}[t]{0.445\textwidth}
\vspace{0pt}
\centering\footnotesize
\caption{\textbf{Entropy settings for Table~\ref{tab:entropy_ablation}.}
The last column gives the eigenvalue floor for the weighted central
covariance. A dash indicates a natural-gradient update.
Rows without a robot name apply to both robots.}
\label{tab:entropy_settings}
\setlength{\tabcolsep}{2pt}
\begin{tabular*}{\linewidth}{@{\extracolsep{\fill}}lccc@{}}
\toprule
Variant & $\gamma_0$ & $\eta_\gamma$ & Variance floor \\
\midrule
Adaptive, H1 & 1 & 1 & --- \\
Adaptive, Go2 & 1 & 0.5 & --- \\
Entropy off & 0 & 0 & --- \\
Fixed & $0.1,1,2,3,5$ & 0 & --- \\
Moment & 0 & 0 & $10^{-4},10^{-3},10^{-2}$ \\
Matched moment, H1 & 0 & 0 & $0.114$ \\
Matched moment, Go2 & 0 & 0 & $0.0817$ \\
\bottomrule
\end{tabular*}
\end{minipage}\hfill
\begin{minipage}[t]{0.53\textwidth}
\vspace{0pt}
\centering\footnotesize
\caption{\textbf{Selected paired entropy comparisons.}
Wins/losses count pairs in which only adaptive Signal-MPC or only
the fixed-$\gamma$ comparator succeeded. $\Delta$ is the adaptive
minus fixed success rate in percentage points, with a 95\% paired
bootstrap interval. Each row uses 30 pairs.}
\label{tab:pairwise}
\setlength{\tabcolsep}{2pt}
\begin{tabular*}{\linewidth}{@{\extracolsep{\fill}}lcccr@{}}
\toprule
Condition & $\gamma$ & Wins/losses & $\Delta$ [95\% CI] & Exact $p$ \\
\midrule
H1, $N=64$ & 0 & 22/0 & $73.3\ [56.7,86.7]$ & $4.768\times10^{-7}$ \\
H1, $N=64$ & 5 & 8/3 & $16.7\ [-3.3,36.7]$ & $0.2266$ \\
H1, $N=128$ & 0 & 29/0 & $96.7\ [90.0,100]$ & $3.725\times10^{-9}$ \\
H1, $N=128$ & 5 & 2/1 & $3.3\ [-6.7,13.3]$ & $1$ \\
Go2, $\sigma=0.10$ & 0 & 30/0 & $100\ [100,100]$ & $1.863\times10^{-9}$ \\
Go2, $\sigma=0.10$ & 5 & 30/0 & $100\ [100,100]$ & $1.863\times10^{-9}$ \\
Go2-Hurdle & 0 & 30/0 & $100\ [100,100]$ & $1.863\times10^{-9}$ \\
\bottomrule
\end{tabular*}
\end{minipage}
\end{table*}

\subsection{Rollout weights and controller settings}
Let $R_k$ be candidate $k$'s mean planning reward over the 21
controls and $s_R$ the population standard deviation of the valid
$R_k$ in the batch. Signal-MPC, MPPI, and DIAL (Sec.~\ref{sec:methodology}) use
$\lambda=\max(\tau s_R,\epsilon_{\mathrm{mach}})$ and
$w^k\propto\exp(R_k/\lambda)$ for valid candidates.
Invalid candidates receive zero weight. With no valid candidates
we skip the update. The factor $1/\lambda$ in
\eqref{eq:structured_G_def} scales the gradient after weighting.

CEM fits each coordinate to the empirical mean and standard
deviation of the valid elites, subject to the floor in
Sec.~\ref{sec:methodology}.

\emph{Entropy and covariance ablations.}
Table~\ref{tab:entropy_settings} specifies the changes to the
full-matrix walking controller. The entropy-off and fixed variants
hold the multiplier constant. The moment variants replace the
covariance by the weighted sample covariance and floor its eigenvalues. The matched floors approximate
$\exp(2\bar{\mathcal H}/d)/(2\pi e)$.

H1 uses marginal interpolation and Go2 uses full covariance
transport in Table~\ref{tab:entropy_ablation}. The nominal entropy
targets are 38 and 12 nats, respectively. Setting the target to
twice the actuator count leaves H1 unchanged and raises Go2 to 24.
For the H1 target sweep we vary the geometric standard deviation
by a factor $b\in\{0.75,1,1.25\}$, giving targets
$38+114\log b$ of $5.20$, $38.00$, and $63.44$ nats.
The reset sweep varies only the terminal standard deviation
($0.1$ or $0.2$) at each multiplier setting.
In the H1 shift comparison, both full and diagonal updates use
$\eta_\Sigma=0.03$, $\eta_\gamma=1$, and $\bar{\mathcal H}=38$,
as in the full variant. Each sweep has its own nominal runs.

\subsection{Paired comparisons and timing}
Table~\ref{tab:pairwise} pairs trials by seed (20000--20029).
Optimizers can consume different random draws within a pair.
The two-sided exact McNemar test conditions on the number of
discordant pairs and uses a binomial null with probability $1/2$.
We report unadjusted exploratory $p$-values. Each of 4,000 bootstrap
replicates resamples 30 seed pairs with replacement. We report
the 2.5th and 97.5th percentiles of the mean differences. These
coincide when all pairs have the same difference. The Wilson intervals in the main text
quantify uncertainty in individual success rates.

In Fig.~\ref{fig:rl} the four sampling methods use seeds
20000--20019 for PushBox and 20000--20029 for Hurdle,
including the follow-up CEM trials. The separate PushBox
entropy-off comparison uses group means. On each task we
evaluate three PPO policies once each (training seeds 100, 200, 300).

All 26 allocations in Table~\ref{tab:timing} use seeds 40000--40029.
We time initialization separately after warm-up and disable
diagnostics and trajectory recording. When a solve misses the
deadline, its solution still supplies the next warm start.
\section{Theoretical Properties}
\label{app:theory}

Gaussian entropy measures the spread of a proposal in knot space.
Effective sample size falls as rollout weights concentrate.
We show how weight variation affects soft-value estimation and
when an entropy constraint bounds that variation.

\subsection{Soft-value estimation at fixed temperature}
\label{sec:theory_weight_collapse}

Fix the state $x$, a proposal $q_\theta=\mathcal N(\mu,\Sigma)$ with
$\Sigma\succ0$, and a temperature $\lambda>0$ before drawing the
samples. Let $f_x(\mathbf U)$ denote the rollout cost including the
spline map. Following the soft-min interpretation of
MPPI~\cite{jordana2025introductionzeroorderoptimizationtechniques},
write \eqref{eq:lse_utility} at state $x$ as
\begin{equation}
  J_\lambda(x,\theta)=-\lambda\log
  \mathbb E_{q_\theta}\!\left[\exp\!\left(-f_x(\mathbf U)/\lambda\right)\right].
  \label{eq:soft_value_theory}
\end{equation}
This describes a fixed-temperature reference case. The controller
in Sec.~\ref{sec:methodology} estimates $\lambda$ from the same
batch it reweights and holds that estimate fixed during
differentiation.

For $N$ independent draws $\mathbf U^k\sim q_\theta$, let
$Y_\lambda(\mathbf U)=\exp(-f_x(\mathbf U)/\lambda)$ and
$\widehat m_N=N^{-1}\sum_{k=1}^N Y_\lambda(\mathbf U^k)$.
The Monte Carlo estimate is
\begin{equation}
  \widehat J_{\lambda,N}(x,\theta)=-\lambda\log\widehat m_N .
  \label{eq:mc_soft_value_theory}
\end{equation}
Assume the rollout cost is finite almost surely,
$m_\lambda=\mathbb E_{q_\theta}[Y_\lambda]>0$, and
$\mathbb E_{q_\theta}[Y_\lambda^2]<\infty$. The coefficient of
variation of the unnormalized weights is
\begin{equation}
  \mathrm{CV}_\lambda(q_\theta)
  =\frac{\sqrt{\mathrm{Var}_{q_\theta}(Y_\lambda)}}{m_\lambda}.
  \label{eq:cv_def}
\end{equation}
The central limit theorem gives
$\widehat m_N-m_\lambda=O_p(N^{-1/2})$.
Expanding $-\lambda\log z$ at $m_\lambda$ gives
\[
  \widehat J_{\lambda,N}-J_\lambda
  =-\frac{\lambda}{m_\lambda}(\widehat m_N-m_\lambda)
    +O_p(N^{-1}).
\]
For nonconstant weights, $\sqrt N(\widehat J_{\lambda,N}-J_\lambda)$
converges in distribution to a centered Gaussian with variance
$\lambda^2\mathrm{CV}_\lambda(q_\theta)^2$. Hence
\begin{equation}
  \widehat J_{\lambda,N}-J_\lambda
  =O_p\!\left(\frac{\lambda\,\mathrm{CV}_\lambda(q_\theta)}{\sqrt N}\right).
  \label{eq:soft_value_mc_error}
\end{equation}
Here $O_p$ denotes boundedness in probability after division by
the indicated scale. Constant weights give zero estimation error.

With $w^k$ as in \eqref{eq:mppi_weights}, the effective sample size
is
\begin{equation}
  N_{\mathrm{eff}}=\frac{1}{\sum_{k=1}^N(w^k)^2}.
  \label{eq:neff}
\end{equation}
Applying the law of large numbers to both sample moments yields
\[
  \frac{N_{\mathrm{eff}}}{N}
  =\frac{\widehat m_N^2}{N^{-1}\sum_{k=1}^N Y_\lambda(\mathbf U^k)^2}
  \xrightarrow{\mathrm{a.s.}}
  \frac{1}{1+\mathrm{CV}_\lambda(q_\theta)^2}.
\]

\emph{Relation to the covariance direction.}
Define the population weight
$w_\lambda(\mathbf U)=Y_\lambda(\mathbf U)/m_\lambda$ and the
Gaussian second-order score
\[
  A(\mathbf U)=\Sigma^{-1}
  \big[(\mathbf U-\mu)(\mathbf U-\mu)^\top-\Sigma\big]\Sigma^{-1}.
\]
Assuming we may differentiate under the integral, two derivatives
of the Gaussian density with respect to $\mu$ give
\begin{equation}
  \frac{\nabla^2_{\mu\mu}m_\lambda}{m_\lambda}
  =\mathbb E_{q_\theta}\!\left[w_\lambda(\mathbf U)A(\mathbf U)\right].
  \label{eq:lse_weighted_second_score}
\end{equation}
The sample counterpart is $\widehat A=\sum_k w^k A(\mathbf U^k)$.
Equation~\eqref{eq:utility_grad_S} estimates the covariance
gradient of $J_\lambda$ as $-\lambda\widehat A/2$.
For the scaled objective $J_\lambda/\lambda$, the direction
in \eqref{eq:structured_G_def} is therefore
$G=-\widehat A/2-\gamma\Sigma^{-1}/2$.
Both mean and covariance updates use these weights without
differentiating $f_x$.

\subsection{A conditional bound on weight variation}
\label{sec:theory_entropy}

Suppose a proposal satisfies the entropy constraint
$\mathcal H(\theta)\ge\bar{\mathcal H}$ in
\eqref{prob:entropy_constrained_TO}. The Gaussian entropy formula
\eqref{eq:gaussian_entropy} then implies
\begin{equation}
  |\Sigma|\ge\delta_{\bar{\mathcal H}}
  :=\frac{\exp(2\bar{\mathcal H})}{(2\pi e)^d}.
  \label{eq:det_lower_bound}
\end{equation}
A determinant bound alone allows arbitrarily small directional
variances, as $\mathrm{diag}(a,1/a)$ illustrates for $a\to0^+$.
Suppose also that for some finite $\bar\sigma>0$,
\begin{equation}
  \Sigma\preceq\bar\sigma^2 I .
  \label{eq:covariance_cap}
\end{equation}
The product of the largest $d-1$ eigenvalues is at most
$(\bar\sigma^2)^{d-1}$. Dividing \eqref{eq:det_lower_bound}
by this upper bound gives
\begin{equation}
  \lambda_{\min}(\Sigma)
  \ge\frac{\delta_{\bar{\mathcal H}}}{(\bar\sigma^2)^{d-1}}
  =:\underline\sigma^2_{\bar{\mathcal H}}>0 .
  \label{eq:eig_lower_bound}
\end{equation}
Thus proposals satisfying both conditions obey
\begin{equation}
  \underline\sigma^2_{\bar{\mathcal H}}I
  \preceq\Sigma\preceq\bar\sigma^2 I .
  \label{eq:uniform_covariance_bounds}
\end{equation}

To relate these bounds to the weights, fix a ball
$\mathcal G_x=B_r(\mathbf u^\star)$ of radius $r>0$ in knot space.
For finite constants $\bar f,\underline f,D$, assume
\begin{align}
  f_x(\mathbf u)&\le\bar f
    &&\text{for all }\mathbf u\in\mathcal G_x,\label{eq:good_set_cost_upper}\\
  f_x(\mathbf u)&\ge\underline f
    &&\text{for all }\mathbf u\in\mathbb R^d,\label{eq:cost_lower_bound}\\
  \|\mu-\mathbf u^\star\|&\le D .\label{eq:mean_good_set_distance}
\end{align}
For $\mathbf u\in\mathcal G_x$ the triangle inequality gives
$\|\mathbf u-\mu\|\le r+D$. By \eqref{eq:uniform_covariance_bounds},
$|\Sigma|^{1/2}\le\bar\sigma^d$ and
$\Sigma^{-1}\preceq I/\underline\sigma^2_{\bar{\mathcal H}}$.
The Gaussian density on the ball therefore satisfies
\begin{equation}
  q_\theta(\mathbf u)\ge
  (2\pi)^{-d/2}\bar\sigma^{-d}
  \exp\!\left(-\frac{(D+r)^2}{2\underline\sigma^2_{\bar{\mathcal H}}}\right)
  =:c_{\min}.
  \label{eq:gaussian_density_lower}
\end{equation}
Integration yields the probability bound
\begin{equation}
  q_\theta(\mathcal G_x)\ge
  \mathrm{Vol}(B_r)c_{\min}=:p_{\min}>0 .
  \label{eq:pmin_good_set}
\end{equation}
The probability of at least one hit in $N$ independent draws is
at least $1-(1-p_{\min})^N$, which can be small in high dimension.

\newpage
By \eqref{eq:cost_lower_bound}, the second moment satisfies
\begin{equation}
  \mathbb E_{q_\theta}[Y_\lambda^2]
  \le\exp(-2\underline f/\lambda).
  \label{eq:y_second_moment_bound}
\end{equation}
Restricting the integral for $m_\lambda$ to $\mathcal G_x$ and
using \eqref{eq:good_set_cost_upper} and \eqref{eq:pmin_good_set}
gives
\begin{equation}
  m_\lambda\ge q_\theta(\mathcal G_x)\exp(-\bar f/\lambda)
  \ge p_{\min}\exp(-\bar f/\lambda).
  \label{eq:y_mean_lower_bound}
\end{equation}
Combining the two moment bounds in \eqref{eq:cv_def} yields
\begin{equation}
  \mathrm{CV}_\lambda(q_\theta)^2
  \le p_{\min}^{-2}\exp\!\left(\frac{2(\bar f-\underline f)}{\lambda}\right)-1 .
  \label{eq:cv_bound}
\end{equation}
The square root $C_{\mathrm{CV}}$ of this bound is common to
all proposals sharing $\lambda$ and the constants in
\eqref{eq:det_lower_bound}--\eqref{eq:mean_good_set_distance}. Thus
\begin{equation}
  \mathrm{CV}_\lambda(q_\theta)\le C_{\mathrm{CV}} .
  \label{eq:cv_constant}
\end{equation}
For $x_t,\theta_t$ fixed before sampling, define the absolute error
$\epsilon_{\mathrm{stat},t}
=|\widehat J_{\lambda,N}(x_t,\theta_t)-J_\lambda(x_t,\theta_t)|$.
By \eqref{eq:soft_value_mc_error}, pointwise as $N\to\infty$,
\begin{equation}
  \epsilon_{\mathrm{stat},t}
  =O_p\!\left(\frac{\lambda C_{\mathrm{CV}}}{\sqrt N}\right).
  \label{eq:estat_bound_conditional}
\end{equation}

\emph{Scope of the bound.}
Equation~\eqref{eq:det_lower_bound} assumes feasibility.
The dual update \eqref{eq:dual} adjusts the multiplier for the next
solve. It leaves the current proposal unchanged. In
Fig.~\ref{fig:mechanism_diagnostics}, $50.9\%$ of the adaptive H1 proposals
fall below the entropy target after the solve.
Even for feasible proposals, increasing the entropy need not
reduce weight variation. For instance, with $U\sim\mathcal N(0,s^2)$,
$f(U)=U^2/2$, and $\lambda=1$, we obtain
$\mathbb E Y_1=(1+s^2)^{-1/2}$ and
$\mathbb E Y_1^2=(1+2s^2)^{-1/2}$.
Thus $\mathrm{CV}_1^2=(1+s^2)/\sqrt{1+2s^2}-1$, which increases
with $s^2$.

Equation~\eqref{eq:estat_bound_conditional} requires a proposal and
temperature fixed before sampling. Algorithm~\ref{alg:signal-MPC}
executes the first command of the mean spline. Relating its cost
to the soft value requires a separate argument. The estimate
alone gives no closed-loop stability guarantee.
\clearpage
\section{Real-World State Estimation}
\label{app:estimator}
In the physical Go2 trial (Fig.~\ref{fig:real_world}), the executor
read joint angles and velocities via Go2Py and subscribed to the
ROS~2 odometry topic \texttt{/odometry/filtered}. The 500\,Hz
contact-aided invariant EKF supplied the base pose and velocity
without external motion capture.

\emph{State definition.}
We define the MPC state to match the MuJoCo/MJX convention used
during GPU-accelerated rollout evaluation. Let $W$ and $B$ denote
the world and base frames, respectively. At each control step, the
executor assembles $\mathbf{x}=(\mathbf{q},\mathbf{v})$ with
\begin{equation}
\begin{aligned}
  \mathbf{q} &= ({}^{W}\mathbf{p}_{B},{}^{W}\mathbf{q}_{B},
    \mathbf{q}_{J}) \in \mathbb{R}^{19},\\
  \mathbf{v} &= ({}^{W}\mathbf{v}_{B},{}^{B}\boldsymbol{\omega}_{B},
    \dot{\mathbf{q}}_{J}) \in \mathbb{R}^{18}.
\end{aligned}
\label{eq:app_state}
\end{equation}
Here \({}^{W}\mathbf{p}_{B}\) is the base position,
\({}^{W}\mathbf{q}_{B}\) is the unit quaternion in $[w,x,y,z]$ order,
and $\mathbf{q}_{J}$ contains the 12 joint angles. The odometry
interface rotates the base linear velocity into the world frame
and retains the angular velocity in the base frame. These 37 state
coordinates exclude internal estimator variables such as IMU biases.

\section{Timing, Synchronization, and System Architecture}
\label{app:timing}
The deployment architecture uses two asynchronous processes
communicating via POSIX shared memory.

\emph{Executor.}
The executor writes the measured state and controller time to
shared memory. Between solves, it continues to select joint
targets from the most recent plan.

\emph{Planner.}
At the start of each solve, the planner records the controller time
$t_{\mathrm{plan}}$ and reinitializes the MJX physics state from the
latest measurements. It evaluates rollouts in parallel on the GPU
and writes the control trajectory before publishing $t_{\mathrm{plan}}$
as the plan timestamp.

\emph{Time delay compensation.}
At controller time $t_{\mathrm{ctrl}}$, the executor computes the
plan age $\delta_t$ and selects the zero-based target index $i$ according to
\begin{equation}
  \delta_t=t_{\mathrm{ctrl}}-t_{\mathrm{plan}},\qquad
  i=\left\lfloor\frac{\delta_t}{\Delta t}\right\rfloor,
  \quad 0\leq\delta_t\leq 16\Delta t.
\label{eq:plan_age}
\end{equation}
Here $\Delta t=20$\,ms is the interval between planned targets.
For example, if the executor first reads a plan 25\,ms after
$t_{\mathrm{plan}}$, it starts at index 1. Several executor cycles
can use the same target. This indexing accounts for computation
time without extrapolating the measured state to the actuation time.

\emph{Planning rate.}
In the hardware trial the GPU planner ran at 40--47\,Hz.
The executor could issue several commands per solve. In the
separate synchronous benchmark in Sec.~\ref{sec:matched_timing},
a solve that missed the 20\,ms deadline left the previous
command in effect.

\newpage
\section{Signal-MPC Implementation on the Go2}
\label{app:signalmpc}

\begin{table}[!ht]
\centering\footnotesize
\caption{\textbf{Go2 walking with full-matrix Signal-MPC.}
Both grids use 20\,ms intervals and include the endpoint.
The simulation column refers to the walking budget sweep
in Table~\ref{tab:sample_efficiency}.}
\label{tab:go2_deployment}
\begin{tabular*}{\linewidth}{@{\extracolsep{\fill}}lcc@{}}
\toprule
Setting & Physical Go2 & Simulated Go2 \\
\midrule
Spline knots per joint & 5 & 6 \\
Decision variables & 60 & 72 \\
Control intervals & 16 & 20 \\
Control vectors & 17 & 21 \\
Horizon duration & 320\,ms & 400\,ms \\
Covariance shift & Marginal & Full \\
Actuator command & Position & Torque \\
\bottomrule
\end{tabular*}
\end{table}

\emph{Control parameterization.}
We parameterized the control sequence with spline knots on a coarse
temporal grid (Table~\ref{tab:go2_deployment}). For the physical
Go2, five knots per joint gave $5\times12=60$ decision variables.
Monotone spline interpolation yielded 17 control vectors at times
$0,\Delta t,\ldots,16\Delta t$, spanning 320\,ms. The planner mapped
each control vector to desired joint positions using
\eqref{eq:action_map} and clipped each target to its command range.

\emph{Warm start.}
The planner updated the full covariance within each solve.
To warm-start the next solve, it shifted the knot means and
marginal variances by the elapsed time between successive plan
timestamps. The shifted variances initialized a diagonal covariance.
In simulated Go2 walking, full transport also carried correlations
across knots (Sec.~\ref{sec:method}).

\emph{Position control.}
The executor low-pass filtered the joint targets selected by
\eqref{eq:plan_age} and sent position commands with zero desired
velocity and zero feedforward torque. The robot's low-level
controller applied position and velocity feedback using the
measured joint state.

\emph{Tracking analysis.}
Let $\hat v_{x,k}$ be the forward component of
\({}^{W}\mathbf{v}_{B}\) at sample $k$, before the additional
smoothing used for Fig.~\ref{fig:real_world}. The post-ramp window
in Sec.~\ref{sec:realworld} comprises the last 1,757 of 2,080 samples
from one trial. With zero-based indices
$\mathcal I=\{323,\ldots,2079\}$ and $v_x^\star=0.45$\,m/s,
we computed
\begin{equation}
  \bar v_x=\frac{1}{|\mathcal I|}\sum_{k\in\mathcal I}\hat v_{x,k},
  \qquad
  \mathrm{MAE}=\frac{1}{|\mathcal I|}
  \sum_{k\in\mathcal I}|\hat v_{x,k}-v_x^\star|.
  \label{eq:go2_tracking}
\end{equation}
Both statistics use onboard estimates of forward speed.
The archive contains no timestamps for this trace, so we specify
the sample indices to allow reproduction without assuming a
logging rate.

\begin{thebibliography}{10}
\providecommand{\url}[1]{#1}
\csname url@samestyle\endcsname
\providecommand{\newblock}{\relax}
\providecommand{\bibinfo}[2]{#2}
\providecommand{\BIBentrySTDinterwordspacing}{\spaceskip=0pt\relax}
\providecommand{\BIBentryALTinterwordstretchfactor}{4}
\providecommand{\BIBentryALTinterwordspacing}{\spaceskip=\fontdimen2\font plus
\BIBentryALTinterwordstretchfactor\fontdimen3\font minus
  \fontdimen4\font\relax}
\providecommand{\BIBforeignlanguage}[2]{{%
\expandafter\ifx\csname l@#1\endcsname\relax
\typeout{** WARNING: IEEEtran.bst: No hyphenation pattern has been}%
\typeout{** loaded for the language `#1'. Using the pattern for}%
\typeout{** the default language instead.}%
\else
\language=\csname l@#1\endcsname
\fi
#2}}
\providecommand{\BIBdecl}{\relax}
\BIBdecl

\bibitem{alvarez2025real}
J.~Alvarez-Padilla, J.~Z. Zhang, S.~Kwok, J.~M. Dolan, and Z.~Manchester,
  ``Real-time whole-body control of legged robots with model-predictive path
  integral control,'' in \emph{Proc. IEEE Int. Conf. Robot. Autom.}, 2025, pp.
  14\,721--14\,727.

\bibitem{dial-mpc}
H.~Xue, C.~Pan, Z.~Yi, G.~Qu, and G.~Shi, ``Full-order sampling-based mpc for
  torque-level locomotion control via diffusion-style annealing,'' in
  \emph{Proc. IEEE Int. Conf. Robot. Autom.}, 2025, pp. 4974--4981.

\bibitem{schramm2026reference}
F.~Schramm, P.~Fabre, N.~Perrin-Gilbert, and J.~Carpentier, ``Reference-free
  sampling-based model predictive control,'' in \emph{Proc. IEEE Int. Conf.
  Robot. Autom.}, 2026.

\bibitem{raicevic2026object}
N.~Raicevic, B.~R. Radhakrishnan, C.~Yu, K.~M.~B. Lee, and N.~Atanasov,
  ``Object-informed model predictive path integral control for non-prehensile
  robot manipulation,'' \emph{arXiv preprint arXiv:2605.30778}, 2026.

\bibitem{hansen2024td}
N.~Hansen, H.~Su, and X.~Wang, ``Td-mpc2: Scalable, robust world models for
  continuous control,'' in \emph{International Conference on Learning
  Representations}, vol. 2024, 2024, pp. 47\,376--47\,405.

\bibitem{wang2026westworld}
Y.~Wang \emph{et~al.}, ``Westworld: A knowledge-encoded scalable trajectory
  world model for diverse robotic systems,'' in \emph{Proc. Int. Conf. Mach.
  Learn.}, vol. 306, 2026, pp. 127\,467--127\,491.

\bibitem{2016WilliamsMPPI}
G.~Williams, P.~Drews, B.~Goldfain, J.~M. Rehg, and E.~A. Theodorou,
  ``Aggressive driving with model predictive path integral control,'' in
  \emph{Proc. IEEE Int. Conf. Robot. Autom.}, 2016, pp. 1433--1440.

\bibitem{williams2017model}
G.~Williams, A.~Aldrich, and E.~A. Theodorou, ``Model predictive path integral
  control: From theory to parallel computation,'' \emph{Journal of Guidance,
  Control, and Dynamics}, vol.~40, no.~2, pp. 344--357, 2017.

\bibitem{williams2017informationtheoreticmodelpredictive}
G.~Williams, P.~Drews, B.~Goldfain, J.~M. Rehg, and E.~A. Theodorou,
  ``Information theoretic model predictive control: Theory and applications to
  autonomous driving,'' 2017.

\bibitem{lin2020handlingpositivedefiniteconstraintbayesian}
W.~Lin, M.~Schmidt, and M.~E. Khan, ``Handling the positive-definite constraint
  in the bayesian learning rule,'' 2020.

\bibitem{lin2022tractablestructurednaturalgradient}
W.~Lin, F.~Nielsen, M.~E. Khan, and M.~Schmidt, ``Tractable structured
  natural-gradient descent using local parameterizations,'' in \emph{Proc. Int.
  Conf. Mach. Learn.}, ser. Proceedings of Machine Learning Research, vol. 139,
  2021, pp. 6680--6691.

\bibitem{kuindersma2016optimization}
S.~Kuindersma \emph{et~al.}, ``Optimization-based locomotion planning,
  estimation, and control design for the atlas humanoid robot,''
  \emph{Autonomous robots}, vol.~40, pp. 429--455, 2016.

\bibitem{DiCarlo2018}
J.~Di~Carlo, P.~M. Wensing, B.~Katz, G.~Bledt, and S.~Kim, ``Dynamic locomotion
  in the mit cheetah 3 through convex model-predictive control,'' in
  \emph{Proc. IEEE/RSJ Int. Conf. Intell. Robots Syst.}, 2018, pp. 1--9.

\bibitem{Meduri2023}
A.~Meduri, P.~Shah, J.~Viereck, M.~Khadiv, I.~Havoutis, and L.~Righetti,
  ``Biconmp: A nonlinear model predictive control framework for whole body
  motion planning,'' \emph{IEEE Trans. Robot.}, vol.~39, no.~2, pp. 905--922,
  Apr. 2023.

\bibitem{Jordana2025}
A.~Jordana, S.~Kleff, A.~Meduri, J.~Carpentier, N.~Mansard, and L.~Righetti,
  ``Structure-exploiting sequential quadratic programming for model-predictive
  control,'' \emph{IEEE Trans. Robot.}, vol.~41, pp. 4960--4974, Aug. 2025.

\bibitem{nguyen2024tinympc}
K.~Nguyen, S.~Schoedel, A.~Alavilli, B.~Plancher, and Z.~Manchester, ``Tinympc:
  Model-predictive control on resource-constrained microcontrollers,'' in
  \emph{Proc. IEEE Int. Conf. Robot. Autom.}, Yokohama, Japan, May. 2024.

\bibitem{posa2014}
M.~Posa, C.~Cantu, and R.~Tedrake, ``A direct method for trajectory
  optimization of rigid bodies through contact,'' \emph{Int. J. Robot. Res.},
  vol.~33, no.~1, pp. 69--81, 2014.

\bibitem{Horak2019}
P.~C. Horak and J.~C. Trinkle, ``On the similarities and differences among
  contact models in robot simulation,'' \emph{IEEE Robot. Autom. Lett.},
  vol.~4, no.~2, pp. 493--499, 2019.

\bibitem{lidec2024}
Q.~Lidec, W.~Jallet, L.~Montaut, I.~Laptev, C.~Schmid, and J.~Carpentier,
  ``Contact models in robotics: A comparative analysis,'' \emph{IEEE Trans.
  Robot.}, vol.~PP, pp. 1--18, 01 2024.

\bibitem{jordana2025introductionzeroorderoptimizationtechniques}
A.~Jordana, J.~Zhang, J.~Amigo, and L.~Righetti, ``An introduction to
  zero-order optimization techniques for robotics,'' 2025.

\bibitem{howell2022predictive}
T.~Howell, N.~Gileadi, S.~Tunyasuvunakool, K.~Zakka, T.~Erez, and Y.~Tassa,
  ``Predictive sampling: Real-time behaviour synthesis with mujoco,''
  \emph{arXiv preprint arXiv:2212.00541}, 2022.

\bibitem{Chua2018}
K.~Chua, R.~Calandra, R.~McAllister, and S.~Levine, ``Deep reinforcement
  learning in a handful of trials using probabilistic dynamics models,'' in
  \emph{Proc. Int. Conf. Neural Inf. Process. Syst.}, ser. NIPS'18.\hskip 1em
  plus 0.5em minus 0.4em\relax Red Hook, NY, USA: Curran Associates Inc., 2018,
  pp. 4759--4770.

\bibitem{hafner2019learning}
D.~Hafner \emph{et~al.}, ``Learning latent dynamics for planning from pixels,''
  in \emph{Proc. Int. Conf. Mach. Learn.}, 2019, pp. 2555--2565.

\bibitem{cem}
Z.~I. Botev, D.~P. Kroese, R.~Y. Rubinstein, and P.~L'Ecuyer, ``The
  cross-entropy method for optimization,'' in \emph{Handbook of Statistics},
  C.~R. Rao and V.~Govindaraju, Eds.\hskip 1em plus 0.5em minus 0.4em\relax
  Elsevier, 2013, vol.~31, pp. 35--59.

\bibitem{covompc}
Z.~Yi, C.~Pan, G.~He, G.~Qu, and G.~Shi, ``{CoVO}-{MPC}: {T}heoretical analysis
  of sampling-based {MPC} and optimal covariance design,'' in \emph{Learning
  for Dynamics and Control Conference}, vol. 242, 2024, pp. 1122--1135.

\bibitem{CC-MPPI}
J.~Yin, Z.~Zhang, E.~Theodorou, and P.~Tsiotras, ``Trajectory distribution
  control for model predictive path integral control using covariance
  steering,'' in \emph{Proc. IEEE Int. Conf. Robot. Autom.}, 2022, pp.
  1478--1484.

\bibitem{CCS-MPPI}
I.~M. Balci, E.~Bakolas, B.~Vlahov, and E.~A. Theodorou, ``Constrained
  covariance steering based tube-mppi,'' in \emph{Proc. Amer. Control Conf.},
  2022, pp. 4197--4202.

\bibitem{schramm2026variance}
F.~Schramm, F.~N. Tiofack, N.~Perrin-Gilbert, M.~Toussaint, and J.~Carpentier,
  ``Variance-reduced model predictive path integral via quadratic model
  approximation,'' in \emph{Robotics Science and Systems}, 2026.

\bibitem{akimoto2010bidirectional}
Y.~Akimoto, Y.~Nagata, I.~Ono, and S.~Kobayashi, ``Bidirectional relation
  between cma evolution strategies and natural evolution strategies,'' in
  \emph{International conference on parallel problem solving from
  nature}.\hskip 1em plus 0.5em minus 0.4em\relax Springer, 2010, pp. 154--163.

\bibitem{wierstra2014natural}
D.~Wierstra, T.~Schaul, T.~Glasmachers, Y.~Sun, J.~Peters, and J.~Schmidhuber,
  ``Natural evolution strategies,'' \emph{J. Mach. Learn. Res.}, vol.~15,
  no.~1, pp. 949--980, 2014.

\bibitem{hansen2016cma}
N.~Hansen, ``The cma evolution strategy: A tutorial,'' \emph{arXiv preprint
  arXiv:1604.00772}, 2016.

\bibitem{stulp2012pi2cma}
F.~Stulp and O.~Sigaud, ``Path integral policy improvement with covariance
  matrix adaptation,'' in \emph{Proc. Int. Conf. Mach. Learn.}, 2012.

\bibitem{ho2020denoising}
J.~Ho, A.~Jain, and P.~Abbeel, ``Denoising diffusion probabilistic models,''
  \emph{Advances in neural information processing systems}, vol.~33, pp.
  6840--6851, 2020.

\bibitem{Ziebart2010ModelingPA}
B.~D. Ziebart, ``Modeling purposeful adaptive behavior with the principle of
  maximum causal entropy,'' in \emph{Carnegie Mellon University Thesis}, 2010.

\bibitem{rawlik2012stochastic}
K.~Rawlik, M.~Toussaint, and S.~Vijayakumar, ``On stochastic optimal control
  and reinforcement learning by approximate inference,'' \emph{Proceedings of
  Robotics: Science and Systems VIII}, 2012.

\bibitem{Kaito2023}
K.~Ito and K.~Kashima, ``Entropic model predictive optimal transport over
  dynamical systems,'' \emph{Automatica}, vol. 152, p. 110980, 2023.

\bibitem{schulman2017equivalence}
J.~Schulman, X.~Chen, and P.~Abbeel, ``Equivalence between policy gradients and
  soft q-learning,'' \emph{arXiv preprint arXiv:1704.06440}, 2017.

\bibitem{Haarnoja2017energy}
T.~Haarnoja, H.~Tang, P.~Abbeel, and S.~Levine, ``Reinforcement learning with
  deep energy-based policies,'' in \emph{Proc. Int. Conf. Mach. Learn.}, 2017,
  pp. 1352--1361.

\bibitem{sac}
T.~Haarnoja \emph{et~al.}, ``Soft actor-critic algorithms and applications,''
  \emph{CoRR}, vol. abs/1812.05905, 2018.

\bibitem{abdolmaleki2015more}
A.~Abdolmaleki, R.~Lioutikov, N.~Lau, L.~P. Reis, J.~Peters, and G.~Neumann,
  ``Model-based relative entropy stochastic search,'' in \emph{Advances in
  Neural Information Processing Systems}, vol.~28, 2015.

\bibitem{huttenrauch2024casmore}
M.~H{\"u}ttenrauch and G.~Neumann, ``Robust black-box optimization for
  stochastic search and episodic reinforcement learning,'' \emph{J. Mach.
  Learn. Res.}, vol.~25, no. 153, pp. 1--44, 2024.

\bibitem{stein2004use}
C.~Stein, P.~Diaconis, S.~Holmes, and G.~Reinert, ``Use of exchangeable pairs
  in the analysis of simulations,'' \emph{Lecture Notes-Monograph Series}, pp.
  1--26, 2004.

\bibitem{nesterov2017random}
Y.~Nesterov and V.~Spokoiny, ``Random gradient-free minimization of convex
  functions,'' \emph{Foundations of Computational Mathematics}, vol.~17, no.~2,
  pp. 527--566, 2017.

\bibitem{zhu2022hessian}
J.~Zhu, ``Hessian estimation via stein's identity in black-box problems,'' in
  \emph{Mathematical and Scientific Machine Learning}.\hskip 1em plus 0.5em
  minus 0.4em\relax PMLR, 2022, pp. 1161--1178.

\bibitem{mujoco_mjx_docs}
{DeepMind Technologies Limited}, ``Mujoco xla (mjx),''
  \url{https://mujoco.readthedocs.io/en/stable/mjx.html}, 2026, muJoCo
  Documentation. Accessed: 2026-01-30.

\bibitem{kurtz2024hydrax}
V.~Kurtz, ``Hydrax: Sampling-based model predictive control on gpu with jax and
  mujoco mjx,'' 2024, https://github.com/vincekurtz/hydrax.

\bibitem{schulman2017proximal}
J.~Schulman, F.~Wolski, P.~Dhariwal, A.~Radford, and O.~Klimov, ``Proximal
  policy optimization algorithms,'' 2017.

\bibitem{hartley2019contactaidedinvariantextendedkalman}
R.~Hartley, M.~Ghaffari, R.~M. Eustice, and J.~W. Grizzle, ``Contact-aided
  invariant extended kalman filtering for robot state estimation,'' 2019.

\end{thebibliography}
\end{document}